\documentclass[10pt]{article}
\usepackage[preprint]{tmlr}

\usepackage{amsmath,amssymb,dsfont}
\usepackage{graphicx}
\usepackage{booktabs,tabularx}
\usepackage{float}
\usepackage{flafter}
\usepackage[labelsep=period]{caption}
\usepackage{xcolor}
\usepackage{url}
\usepackage[bottom,belowfloats]{footmisc}
\usepackage{hyperref}

\floatstyle{ruled}
\newfloat{algorithm}{tbp}{loa}
\floatname{algorithm}{Algorithm}
\floatstyle{plain}

\newenvironment{anchoredfigure}
  {\begingroup\setlength{\intextsep}{0pt}\begin{figure}[H]}
  {\end{figure}\endgroup}

\graphicspath{{figures/}}
\definecolor{citationblue}{HTML}{1F4E99}
\hypersetup{colorlinks=true,linkcolor=black,citecolor=citationblue,urlcolor=citationblue}
\DeclareMathOperator*{\argmax}{arg\,max}
\DeclareMathOperator*{\argmin}{arg\,min}
\newcommand{\runin}[1]{\textsf{\textbf{#1}}\hspace{0.5em}}
\newcommand{\emoji}[1]{\raisebox{-0.15\height}{\includegraphics[width=11pt]{emoji/#1.png}}}

\title{Inverse Folding with Assignment Flow Matching}
\author{\name François Rozet \email frozet@eit.org \\
  \addr Ellison Institute of Technology
  \AND
  \name David Narganes-Carlon \email dnarganescarlon@eit.org \\
  \addr Ellison Institute of Technology
  \AND
  \name Flaviu Cipcigan \email fcipcigan@eit.org \\
  \addr Ellison Institute of Technology}

\begin{document}
\raggedbottom
\maketitle

\begin{abstract}
Inverse folding is the task of designing protein sequences compatible with a given backbone and molecular environment. Leading approaches choose residues autoregressively, in a number of steps that grows with sequence length. In this work, we introduce InverseFlow, a message-passing neural network that updates all residues in parallel through continuous flow matching. We propose a simple formulation of assignment flow matching where the flow velocity is a closed-form function of the categorical denoising posterior, learned by cross-entropy. This lets us derive a second-order sampler that is accurate with few network evaluations. We benchmark InverseFlow on 1172 protein complexes from FoldBench. At matched diversity, InverseFlow improves native sequence recovery by 1.6-2.3 percentage points and refolding rate by 1.2-5.3 percentage points over LigandMPNN, while generating designs in a third of the GPU time.
\end{abstract}

\section{Introduction}\label{sec:introduction}

Protein design enables the creation of new catalysts~\citep{ahern2026atomlevel}, binders to therapeutic targets~\citep{watson2023novo}, and proteins that recognize small molecules or nucleic acids~\citep{dauparas2025atomic}. These applications have in common the need to find sequences compatible with a target backbone and its molecular environment, a task known as inverse folding. Formally, let $y_{1 : L} = (y_{1} , \ldots , y_{L}) \in \{1 , \ldots , K\}^{L}$ denote a sequence of $L$ residues over an alphabet of size $K$, $b_{1 : L} \in \mathbb{R}^{3 \times 4 \times L}$ the target backbone atom (N, $\mathrm{C}_{\alpha}$, C, O) coordinates, and $c \in \mathbb{R}^{3 \times A} \times \mathbb{N}^{A}$ the coordinates and atomic numbers of the $A$ surrounding atoms. For a complex with multiple protein chains, $y_{1 : L}$ can be the concatenation of their sequences, with $L$ their total length. The goal is to sample from the joint conditional distribution $P(y_{1 : L} \mid b_{1 : L} , c)$.

Deep learning has made inverse folding both fast and broadly applicable. ProteinMPNN~\citep{dauparas2022robust} uses a message-passing neural network (MPNN) to encode the backbone and decode residues autoregressively. LigandMPNN~\citep{dauparas2025atomic} extends this approach to explicitly account for context atoms, enabling sequence design around small molecules, nucleotides, and metals. Both models assign residues one at a time, making the number of decoding steps grow with the size of the complex. To reduce the number of sampling steps, \citet{yang2023fast} adapt ProteinMPNN to decode several residues at a time. This approach is akin to masked diffusion, as implemented in other recent inverse folding models~\citep{yi2023graph,bai2025maskpriorguided,yi2025allatom}, where several tokens are independently sampled at each step, given the partially masked sequence~\citep{liu2025discrete}. With too few steps, choosing tokens independently can produce incompatible combinations, even when each token is plausible on its own. In the worst case, generating valid sequences reliably requires a number of steps that grows linearly with sequence length~\citep{feng2025theoretical}.

Recent progress in continuous diffusion language models (CDLMs) suggests an alternative to discrete decoding~\citep{li2022diffusionlm,dieleman2022continuous,deschenaux2026simplex}. These models iteratively denoise continuous representations of all tokens in parallel. However, the geometry of these representations matters. On the probability simplex, linear interpolation from noise to one-hot targets shrinks the support of each category as sampling progresses. This can rule out categories before the endpoint and introduce discontinuities in the flow velocity, making numerical integration sensitive to the step size~\citep{stark2024dirichlet,williams2026simplextoeuclidean}. In addition, scaling studies have found that CDLMs can require substantially more training compute than autoregressive models to reach comparable perplexity on text modalities~\citep{yang2026continuous}.

In this work, we introduce InverseFlow, a continuous flow matching model that designs protein sequences in parallel (Figure~\ref{fig:overview}). The underlying MPNN is trained to predict the distribution of each residue from the backbone, molecular context, and noisy sequence representation on the probability simplex.

\par\vfill
\begin{anchoredfigure}
  \centering
  \includegraphics[width=\linewidth,height=0.82\textheight,keepaspectratio]{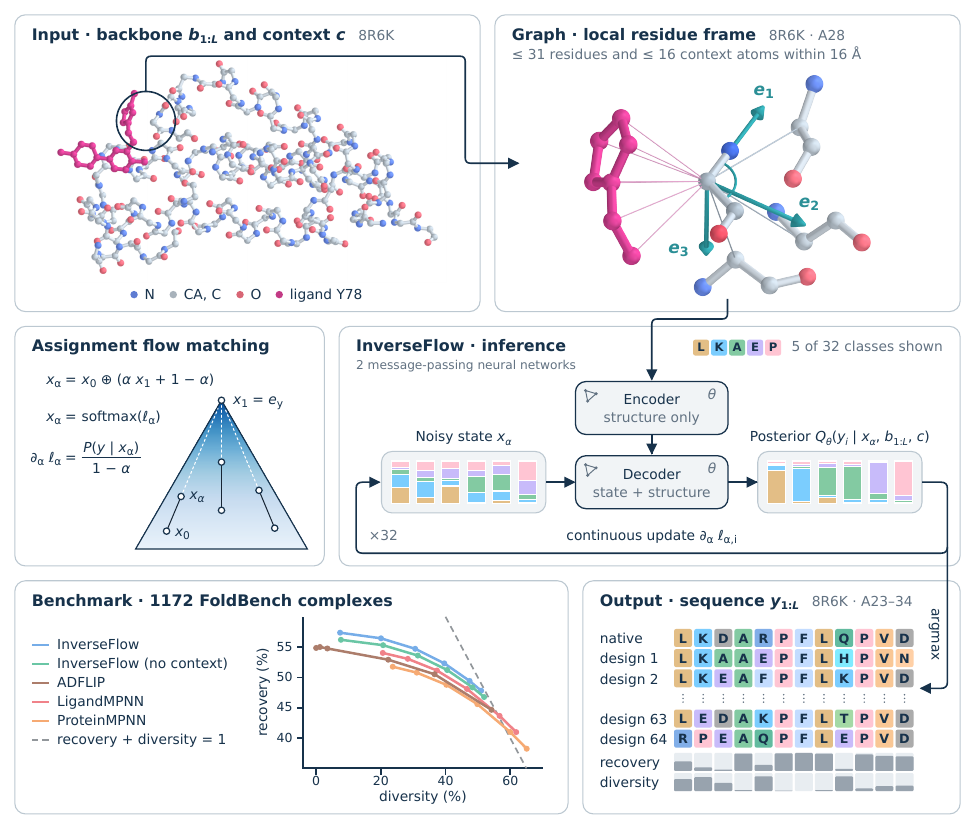}
  \caption{InverseFlow designs sequences for a target backbone and its molecular context. The molecular geometry is represented by a directed graph linking neighboring residues and context atoms. Edge features include the positions of the sending node's atoms in the receiving node's local frame, determined by the N-Ca-C plane. These relative positions are invariant to global rotations and translations. The sequence generation task is framed as continuous flow matching on the probability simplex. Under the proposed assignment interpolant, the state $x_{\alpha}$ follows a straight path on the simplex. With a uniform Dirichlet distribution for the noise $x_{0}$, the induced conditional distributions $p(x_{\alpha} \mid x_{1})$ have full support on the open simplex for all times $\alpha < 1$. The resulting logit velocity $\partial_{\alpha} \ell_{\alpha}$ is a closed-form function of the categorical denoising posterior $P(y \mid x_{\alpha})$. InverseFlow learns this posterior during training by minimizing cross-entropy. At inference, it integrates the flow to update all residues in parallel. Residue identities are assigned only at the final step. On FoldBench interfaces, InverseFlow recovers more native residues than LigandMPNN at matched diversity.}
  \label{fig:overview}
\end{anchoredfigure}

\clearpage

\noindent We propose a simple formulation of assignment flow matching~\citep{boll2025generative} based on the assignment interpolant. This interpolant gives a closed-form velocity in terms of the categorical denoising posterior, which we learn by cross-entropy. We also derive a higher-order sampler for the closed-form flow, achieving accurate sampling in few neural evaluations.

We train InverseFlow on experimentally determined structures from the Protein Data Bank (PDB) and benchmark it against existing inverse-folding methods on 1172 protein complexes from FoldBench~\citep{xu2025benchmarking}, spanning interactions of proteins with other proteins, peptides, small molecules, DNA, and RNA. We measure design quality alongside diversity from 64 designs for each complex, method, and temperature combination. At matched diversity, InverseFlow improves native sequence recovery by 1.6-2.3 percentage points (pp) and refolding rate by 1.2-5.3 pp over the autoregressive LigandMPNN on the full benchmark. With 32 integration steps, InverseFlow generates the FoldBench designs in a third of the GPU time required by ProteinMPNN.

In the following, we present our main contributions in three sections. In Section~\ref{sec:method}, we motivate and develop the proposed continuous categorical flow and derive its sampler. Readers primarily interested in the inverse-folding application can proceed directly to Section~\ref{sec:architecture} for the description of InverseFlow and Section~\ref{sec:experiments} for its evaluation.

\section{Assignment flow matching}\label{sec:method}

In this section, we propose and motivate the assignment interpolant for continuous categorical flow matching. As this contribution is not bound to the task of inverse folding, we temporarily omit the backbone $b_{1 : L}$ and context $c$ from the notation, to focus on a set of categorical random variables $y_{1 : L} \in \{1 , \ldots , K\}^{L}$ following a joint probability distribution $P(y_{1 : L})$ of interest.

\subsection{Continuous flow matching}

Let $p_{0}(x)$ and $p_{1}(x)$ be two arbitrary distributions over $\mathcal{X} \subseteq \mathbb{R}^{D}$ and $I : [0 , 1] \times \mathcal{X} \times \mathcal{X} \to \mathcal{X}$ be a sufficiently smooth interpolant such that $I(0 , x_{0} , x_{1}) = x_{0}$ and $I(1 , x_{0} , x_{1}) = x_{1}$. The central idea behind continuous flow matching~\citep{lipman2023flow,liu2023flow} is that the interpolation $x_{\alpha} = I(\alpha , x_{0} , x_{1})$ for random draws $x_{0} \sim p_{0}$ and $x_{1} \sim p_{1}$ determines a series of intermediate marginal distributions $p_{\alpha}(x)$ and a probability flow ODE
\begin{equation}
  \partial_{\alpha} x_{\alpha} = \mathbb{E}_{p(x_{0} , x_{1} \mid x_{\alpha})} [\partial_{\alpha} I(\alpha , x_{0} , x_{1})]
  \label{eq:probability-flow-ode}
\end{equation}
that provides a bijective mapping between any two marginals. In other words, one can first sample $x_{0} \sim p_{0}$, then solve Eq.~\eqref{eq:probability-flow-ode} from $\alpha = 0$ to $1$, to obtain $x_{1} \sim p_{1}$.

\subsection{Simplex interpolant and velocity}\label{sec:interpolant}

To adapt this framework to categorical data, we have to define three components: a base distribution $p_{0}$, a target distribution $p_{1}$, and an interpolant $I$. Let us consider the case of a single categorical random variable $y \in \{1 , \ldots , K\}$ with distribution $P(y)$ first, and generalize to the set $y_{1 : L}$ later. The target distribution $p_{1}(x) = \sum_{k = 1}^{K} P(y = k) \, \delta (e_{k} - x)$ is a mixture of Dirac masses at the vertices $e_{k}$ of the probability simplex $\Delta_{K - 1} = \{x \in \mathbb{R}^{K} : x \cdot \mathds{1} = 1 , x \geq 0\}$. Following \citet{stark2024dirichlet}, we choose the uniform Dirichlet distribution $p_{0}(x) = \operatorname{Dir}(x \mid \mathds{1}) = \Gamma (K)$ as base distribution, where $\mathds{1} = \sum_{k = 1}^{K} e_{k}$ is the all-ones vector.

\begin{figure}[!bp]
  \centering
  \includegraphics[width=\linewidth,height=0.82\textheight,keepaspectratio]{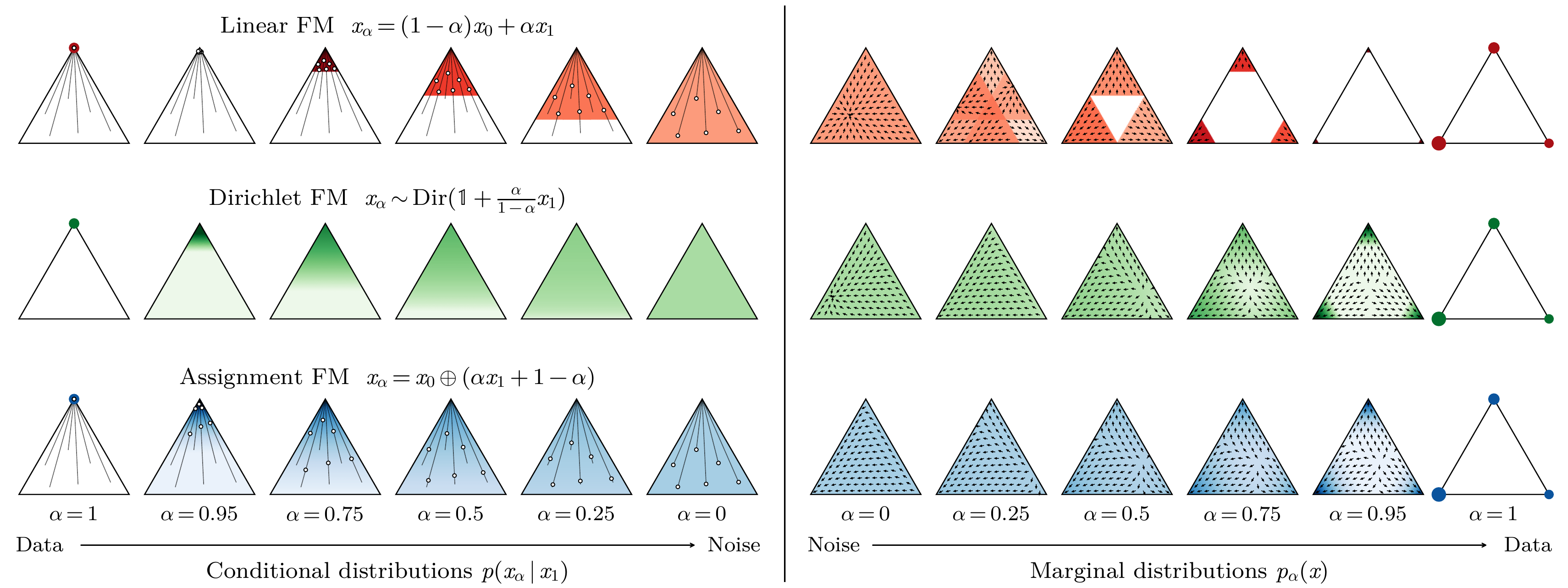}
  \caption{(Left) Conditional distributions $p(x_{\alpha} \mid x_{1})$ for the target vertex $x_{1} = e_{1}$. The assignment interpolant determines unique trajectories between the target $x_{1}$ and the noise vector $x_{0} \sim \operatorname{Dir}(\mathds{1})$, while inducing conditional distributions $p(x_{\alpha} \mid x_{1})$ with full support on the open simplex $\Delta_{K - 1}^{\circ}$. (Right) Marginal distributions $p_{\alpha}(x)$ under the category prior $P(y) = (0.3 , 0.5 , 0.2)$. For Dirichlet and Assignment FM, the density $p_{\alpha}(x)$ and its velocity field are defined everywhere at all times $\alpha < 1$.}
  \label{fig:paths}
\end{figure}

The simplest interpolant would be the linear interpolation $I(\alpha , x_{0} , x_{1}) = (1 - \alpha) x_{0} + \alpha x_{1}$, as used by most flow matching applications for continuous data. It transfers a fraction $\alpha$ of the non-target probability mass to the target category, so the target probability in $x_{\alpha}$ is at least $\alpha$. However, as argued and verified by \citet{stark2024dirichlet}, this choice leads to pathological behaviors due to the discontinuities and shrinking support of the resulting marginals $p_{\alpha}(x)$, illustrated in Figure~\ref{fig:paths}. \citet{stark2024dirichlet} attribute this limitation to the interpolant perspective as a whole, and specify instead a Dirichlet conditional probability path\footnote{We reparametrize the time variable as $\frac{\alpha}{1 - \alpha}$ in Dirichlet FM to compare the paths on the same time scale.}
\begin{equation}
  p(x_{\alpha} \mid x_{1}) = \operatorname{Dir}(x_{\alpha} \mid \mathds{1} + \frac{\alpha}{1 - \alpha} x_{1}) ,
  \label{eq:dirichlet-path}
\end{equation}
thereby ensuring full support over the open simplex $\Delta_{K - 1}^{\circ} = \{x \in \Delta_{K - 1} : x > 0\}$ at all times $\alpha < 1$. While this choice resolves the issues introduced by the linear interpolant, it loses the closed-form conditional velocity $\partial_{\alpha} I(\alpha , x_{0} , x_{1})$ used in Eq.~\eqref{eq:probability-flow-ode}.

We instead propose the assignment interpolant
\begin{equation}
  I(\alpha , x_{0} , x_{1}) = x_{0} \oplus (\alpha x_{1} + 1 - \alpha) ,
  \label{eq:assignment-interpolant}
\end{equation}
where $x \oplus z = \frac{x \odot z}{x \cdot z}$ denotes the perturbation operation from Aitchison geometry~\citep{aitchison1982statistical}. Intuitively, the perturbation boosts the target probability by a factor $\frac{1}{1 - \alpha}$ relative to other categories. For any noise vector $x_{0} \in \Delta_{K - 1}^{\circ}$ in the open simplex and any target vertex $x_{1} = e_{k}$, Eq.~\eqref{eq:assignment-interpolant} satisfies the interpolant boundary conditions $I(0 , x_{0} , x_{1}) = x_{0} \oplus \mathds{1} = x_{0}$ and $I(1 , x_{0} , x_{1}) = x_{0} \oplus e_{k} = e_{k} = x_{1}$. For fixed endpoints, this interpolant traces the conditional curves of assignment flow matching~\citep{boll2025generative} up to a change of time $u = - \log (1 - \alpha)$.

With the uniform Dirichlet base distribution, this interpolant induces a scaled Dirichlet~\citep{monti2011notes} conditional probability path
\begin{equation}
  p(x_{\alpha} \mid x_{1}) = \Gamma (K) \frac{1 - \alpha}{(1 - \alpha x_{\alpha} \cdot x_{1})^{K}} ,
  \label{eq:scaled-dirichlet-path}
\end{equation}
which also ensures full support over the open simplex $\Delta_{K - 1}^{\circ}$ at all times $\alpha < 1$. The same holds for any base distribution $p_{0}$ with full support over the open simplex, such as Dirichlet or logistic-normal distributions.

In logit coordinates, the assignment interpolant takes a simple additive form. It increases the target logit by $- \log (1 - \alpha)$ and leaves the other logits fixed. For $\alpha < 1$, we write
\begin{equation}
  \ell_{\alpha} = \log x_{0} - \log (1 - \alpha) \: x_{1} ,
\end{equation}
where $x_{\alpha} = \operatorname{softmax}(\ell_{\alpha})$. Differentiating gives the conditional logit velocity
\begin{equation}
  \partial_{\alpha} \ell_{\alpha} = \frac{x_{1}}{1 - \alpha} ,
  \label{eq:conditional-velocity}
\end{equation}
which only depends on the target $x_{1}$ and time $\alpha$. By the chain rule, the conditional simplex velocity is
\begin{equation}
  \partial_{\alpha} I(\alpha , x_{0} , x_{1}) = J(x_{\alpha}) \: \partial_{\alpha} \ell_{\alpha} = J(x_{\alpha}) \frac{x_{1}}{1 - \alpha} ,
\end{equation}
where $J(x_{\alpha}) = \operatorname{diag}(x_{\alpha}) - x_{\alpha} x_{\alpha}^{\top}$ is the Jacobian of the state $x_{\alpha}$ with respect to the logits $\ell_{\alpha}$. Since this Jacobian is fixed given $x_{\alpha}$, it factors out of the conditional expectation in Eq.~\eqref{eq:probability-flow-ode}, giving
\begin{equation}
  \partial_{\alpha} x_{\alpha} = \mathbb{E} [J(x_{\alpha}) \frac{x_{1}}{1 - \alpha} \mid x_{\alpha}] = J(x_{\alpha}) \frac{\mathbb{E} [x_{1} \mid x_{\alpha}]}{1 - \alpha} .
\end{equation}

We recover this simplex flow by applying softmax to the solution of the logit flow
\begin{equation}
  \partial_{\alpha} \ell_{\alpha} = \frac{\mathbb{E} [x_{1} \mid x_{\alpha}]}{1 - \alpha} = \frac{P(y \mid x_{\alpha})}{1 - \alpha} ,
  \label{eq:flow-velocity}
\end{equation}
where $P(y \mid x_{\alpha})$ is the categorical posterior. Under the change of time $u = - \log (1 - \alpha)$, the resulting simplex dynamics form an assignment flow~\citep{astrom2017image,savarino2024geometric} with the categorical posterior as affinity.

\subsection{Posterior training}

Following \citet{stark2024dirichlet}, we approximate the posterior $P(y \mid x_{\alpha})$ with a classifier $Q_{\theta}(y \mid x_{\alpha})$ trained to minimize the standard cross-entropy (CE) loss
\begin{equation}
  \mathcal{L} (\theta , \alpha) = \mathbb{E}_{P(y)} \mathbb{E}_{p(x_{\alpha} \mid y)} [- \log Q_{\theta}(y \mid x_{\alpha})] .
\end{equation}

Intuitively, the cross-entropy becomes smaller as $\alpha$ approaches 1 and the target $y$ becomes dominant in the state $x_{\alpha}$. However, there is a non-zero probability at any $\alpha < 1$ that the target $y$ does not dominate. We define the probability for the state $x_{\alpha}$ to ``give away'' the target $y$ as the probability that its largest element (MAP) identifies the target
\begin{equation}
  G(\alpha) = P(y = \argmax_{k} x_{\alpha} \cdot e_{k}) = \mathbb{E}_{P(y)} [P(y = \argmax_{k} x_{\alpha} \cdot e_{k} \mid y)] = \prod_{k = 1}^{K - 1} \frac{k}{k + 1 - \alpha} .
  \label{eq:give-away}
\end{equation}

\begin{figure}[!bp]
  \centering
  \includegraphics[width=\linewidth,height=0.82\textheight,keepaspectratio]{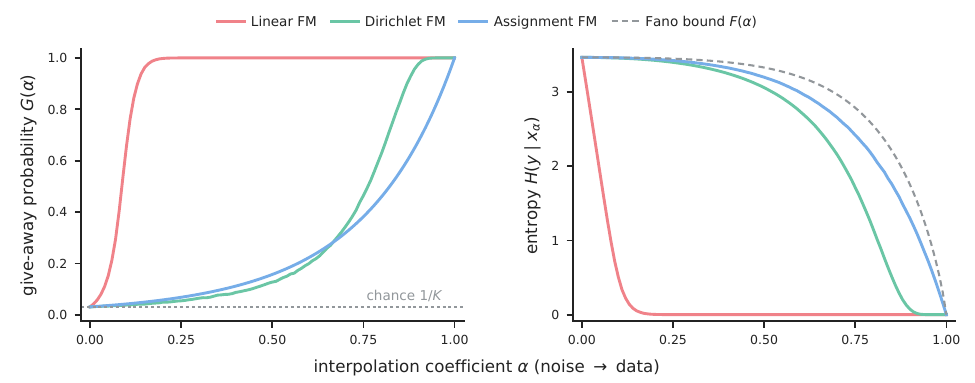}
  \caption{Target identifiability along the three flows for $K = 32$. (Left) Probability that the target category $y$ is the largest element of the perturbed state $x_{\alpha}$. The Assignment FM curve uses Eq.~\eqref{eq:give-away}. The other curves are Monte Carlo estimates from 100000 samples per coefficient $\alpha$. (Right) Expected posterior entropy (in nats) under a uniform category prior. Estimates use 100000 samples per $\alpha$. The dashed curve is the Fano bound $F(\alpha)$ from Eq.~\eqref{eq:fano}.}
  \label{fig:commitment}
\end{figure}

As illustrated in Figure~\ref{fig:commitment}, this probability smoothly increases from $\frac{1}{K}$ at $\alpha = 0$ to one at $\alpha = 1$. This means that the classifier $Q_{\theta}$ should keep some uncertainty in low-noise (high $\alpha$) regimes. However, as the parameters $\theta$ are shared across all levels $\alpha$, there is a risk that the classifier prioritizes the more challenging high-noise (low $\alpha$) regimes.

In the diffusion modeling literature, this imbalance is sometimes addressed by reweighting the loss across noise levels~\citep{song2021scorebased,karras2022elucidating}. In our case, the minimal expected cross-entropy loss is the conditional entropy of the posterior $H(y \mid x_{\alpha})$. Since the latter has no closed-form expression for the chosen Dirichlet base distribution $p_{0}$, we instead use the upper bound given by Fano's inequality~\citep{fano1961transmission}
\begin{equation}
  H(y \mid x_{\alpha}) \leq F(\alpha) = - G(\alpha) \log G(\alpha) - (1 - G(\alpha)) \log \frac{1 - G(\alpha)}{K - 1} .
  \label{eq:fano}
\end{equation}

Finally, the weighted training objective becomes
\begin{equation}
  \argmin_{\theta} \mathbb{E}_{p(\alpha)} [w(\alpha) \: \mathcal{L} (\theta , \alpha)] ,
  \label{eq:loss}
\end{equation}
with $w(\alpha) = \frac{F(0)}{F(\alpha)}$ the loss weight and $p(\alpha)$ the distribution of $\alpha \in [0 , 1 - \varepsilon]$ during training, with $\varepsilon = 10^{- 4}$ in our experiments.

\subsection{Multiple categorical variables}\label{sec:multiple}

We now return to the set of categorical variables $y_{1 : L}$. Following \citet{stark2024dirichlet}, we relax each variable $y_{i}$ onto its own simplex, such that the state $x_{\alpha} = (x_{\alpha , 1} , \ldots , x_{\alpha , L})$ lies in the multi-simplex $\Delta_{K - 1}^{L}$. The target $x_{1}$ stacks the vertices $e_{y_{i}}$ and the base distribution $p_{0}$ draws each $x_{0 , i}$ independently from $\operatorname{Dir}(\mathds{1})$. The interpolant and softmax act separately on each variable, and the conditional path factorizes as $p(x_{\alpha} \mid x_{1}) = \prod_{i = 1}^{L} p(x_{\alpha , i} \mid x_{1 , i})$. Averaging the conditional logit velocity $\frac{x_{1 , i}}{1 - \alpha}$ over the posterior given the entire state gives
\begin{equation}
  \partial_{\alpha} \ell_{\alpha , i} = \frac{P(y_{i} \mid x_{\alpha})}{1 - \alpha} ,
\end{equation}
where $P(y_{i} \mid x_{\alpha})$ is the posterior marginal of $y_{i}$. The variables are updated in parallel and remain coupled through their posteriors.

As the flow velocity \eqref{eq:flow-velocity} only requires these marginals, and not the joint posterior $P(y_{1 : L} \mid x_{\alpha})$, we can train a factorized classifier $\prod_{i = 1}^{L} Q_{\theta}(y_{i} \mid x_{\alpha})$ by minimizing the sum of the per-variable cross-entropies, which recovers the marginals $Q_{\theta}(y_{i} \mid x_{\alpha}) = P(y_{i} \mid x_{\alpha})$. The weighting of Eq.~\eqref{eq:loss} remains valid, since $H(y_{i} \mid x_{\alpha}) \leq H(y_{i} \mid x_{\alpha , i}) \leq F(\alpha)$.

\subsection{Adams-Bashforth sampling}\label{sec:sampling}

To generate samples, we integrate the logit flow \eqref{eq:flow-velocity} in $N$ steps with boundaries $0 = \alpha_{0} < \alpha_{1} < \cdots < \alpha_{N} = 1$. We replace the posterior marginals with the classifier predictions $q_{i}(\alpha) = Q_{\theta}(y_{i} \mid x_{\alpha})$, where $x_{\alpha} = \operatorname{softmax}(\ell_{\alpha})$ is computed separately at each position. The logits then satisfy
\begin{equation}
  \ell_{b} = \ell_{a} + \int_{a}^{b} \frac{q(u)}{1 - u} \,\mathrm{d} u
  \label{eq:log-ode}
\end{equation}
for any $0 \leq a < b < 1$. The integral cannot be computed exactly, as $q(u)$ depends on the unknown states $x_{u}$ within the step. Following exponential integrator methods~\citep{coudiere2018exponential}, we evaluate the classifier once at the start of each step $[\alpha_{n} , \alpha_{n + 1}]$ and approximate $q(u)$ by the Lagrange polynomial of degree $m$ that interpolates the $m + 1$ latest predictions
\begin{equation}
  \tilde{q} (u) = \sum_{j = 0}^{m} \lambda_{j} (u) \: q(a_{j}) , \quad \lambda_{j} (u) = \prod_{k \ne j} \frac{u - a_{k}}{a_{j} - a_{k}} .
\end{equation}

Its nodes are the starts $a_{j} = \alpha_{n - j}$ of the current ($j = 0$) and $m$ previous ($j = 1 , \ldots , m$) steps. Integrating the polynomial $\tilde{q} (u)$ instead of the predictions $q(u)$ gives
\begin{equation}
  \ell_{b} = \ell_{a} + \sum_{j = 0}^{m} w_{j} q(a_{j}) , \quad w_{j} = \int_{a}^{b} \frac{\lambda_{j} (u)}{1 - u} \,\mathrm{d} u ,
  \label{eq:exponential-step}
\end{equation}
where the weights $w_{j}$ are closed-form. For $m = 0$, the basis is $\lambda_{0} (u) = 1$ and the weight $w_{0} = h = \log \frac{1 - a}{1 - b}$, which gives the exponential Euler step
\begin{equation}
  \ell_{b} = \ell_{a} + h q(a) .
  \label{eq:euler}
\end{equation}

For $m = 1$, the basis polynomials are $\lambda_{0} (u) = \frac{u - a_{1}}{a - a_{1}}$ and $\lambda_{1} (u) = \frac{a - u}{a - a_{1}}$, which gives the second-order exponential Adams-Bashforth step
\begin{equation}
  \ell_{b} = \ell_{a} + (h + d) q(a) - d q(a_{1}) , \quad d = \frac{(1 - a) h - (b - a)}{a - a_{1}} .
  \label{eq:ab2}
\end{equation}

As $m$ previous predictions are reused, each step requires a single evaluation of the classifier, which is the strength of multi-step solvers. Since the factor $\frac{1}{1 - u}$ is integrated exactly, the discretization error comes from extrapolating $q(u)$. In practice, we start with exponential Euler and increase the interpolation degree as predictions become available. Once $m + 1$ predictions are available, the multistep update has order $m + 1$ for smooth $q(u)$~\citep{coudiere2018exponential}.

At the final step, the logit increment in Eq.~\eqref{eq:exponential-step} grows as $h \tilde{q} (1)$ as $b \to 1$. If the extrapolated prediction has a unique maximum, softmax concentrates all probability on that category. We therefore assign each variable to the category
\begin{equation}
  \hat{y}_{i} = \argmax_{k} \tilde{q}_{i} (1) \cdot e_{k} .
  \label{eq:endpoint}
\end{equation}

Given the initial noise $x_{0}$, the sampling procedure, summarized in Algorithm~\ref{alg:sampling}, is fully deterministic.

\begin{algorithm}[H]
\setlength{\tabcolsep}{0pt}
\caption{Exponential Adams-Bashforth sampling with variable-order startup.}
\label{alg:sampling}
\newcommand{\algorithmcomment}[1]{\hfill\quad\mbox{\# #1}}
\begin{tabularx}{\linewidth}{@{}r@{\quad}X@{}}
 & \textbf{Input:} classifier $Q_{\theta}$, initial state $x_{0}$, boundaries $0 = \alpha_{0} < \alpha_{1} < \cdots < \alpha_{N} = 1$, degree $m$ \\[0.35em]
1 & $\ell_{0} \gets \log x_{0}$ \\[0.35em]
2 & \textbf{for} $n = 0 , \ldots , N - 1$ \textbf{do} \\[0.35em]
3 & \hspace*{1.2em}$x_{\alpha_{n}} \gets \operatorname{softmax}(\ell_{\alpha_{n}})$\algorithmcomment{softmax per position} \\[0.35em]
4 & \hspace*{1.2em}$q(\alpha_{n}) \gets (Q_{\theta}(y_{i} \mid x_{\alpha_{n}}))_{i = 1}^{L}$\algorithmcomment{single classifier evaluation} \\[0.35em]
5 & \hspace*{1.2em}\textbf{if} $\alpha_{n + 1} < 1$ \textbf{then} \\[0.35em]
6 & \hspace*{2.4em}$w_{j} \gets \int_{\alpha_{n}}^{\alpha_{n + 1}} \lambda_{j} (u) (1 - u)^{- 1} \,\mathrm{d} u$ for $j = 0 , \ldots , \min (m , n)$\algorithmcomment{closed-form weights} \\[0.35em]
7 & \hspace*{2.4em}$\ell_{\alpha_{n + 1}} \gets \ell_{\alpha_{n}} + \sum_{j = 0}^{\min (m , n)} w_{j} q(\alpha_{n - j})$\algorithmcomment{Eq.~\eqref{eq:exponential-step}} \\[0.35em]
8 & \hspace*{1.2em}\textbf{else} \\[0.35em]
9 & \hspace*{2.4em}$\hat{y}_{i} \gets \argmax_{k} \tilde{q}_{i} (1) \cdot e_{k}$ for $i = 1 , \ldots , L$\algorithmcomment{Eq.~\eqref{eq:endpoint}} \\[0.35em]
10 & \textbf{return} $\hat{y}_{1 : L}$ \\[0.35em]
\end{tabularx}
\end{algorithm}

\subsection{Time schedule}\label{sec:schedule}

Both the training distribution $p(\alpha)$ in Eq.~\eqref{eq:loss} and the step boundaries $\alpha_{n}$ in Section~\ref{sec:sampling} require a schedule for the coefficient $\alpha$. Evenly spaced coefficients are a poor choice, as the information about the target revealed by the state $x_{\alpha}$ is far from linear in $\alpha$. As illustrated in Figure~\ref{fig:commitment}, the give-away probability $G(\alpha)$ increases slowly from $\frac{1}{K}$ and only rises sharply as $\alpha \to 1$. Instead, we define the coefficient $\alpha (t)$ as a function of a time $t \in [0 , 1]$, such that $G(\alpha (t))$ follows a prescribed increasing function $g(t)$ with $g(0) = 0$ and $g(1) = 1$. As Eq.~\eqref{eq:give-away} is not easily inverted, we rely on the lower bound
\begin{equation}
  G(\alpha) = \prod_{k = 1}^{K - 1} \frac{k}{k + 1 - \alpha} \geq \alpha^{H_{K - 1}} , \quad H_{K - 1} = \sum_{k = 1}^{K - 1} \frac{1}{k} ,
  \label{eq:give-away-bound}
\end{equation}
which is tight near $\alpha = 1$. We therefore set
\begin{equation}
  \alpha (t) = g(t)^{\frac{1}{H_{K - 1}}} ,
  \label{eq:schedule}
\end{equation}
which guarantees $G(\alpha (t)) \geq g(t)$. We find $g(t) = t^{2}$ to work well experimentally. During training, we draw $t$ uniformly in $[0 , 1]$, which determines $p(\alpha)$. During sampling, we space time evenly, that is $\alpha_{n} = \alpha (\frac{n}{N})$.

In the context of language modeling, \citet{dieleman2022continuous} fit a time warp to the cross-entropy observed during training so that predictive uncertainty changes approximately linearly in warped time. The choice $g(t) = t$ in our schedule would analogously make the lower bound on give-away probability linear in time.

\section{InverseFlow}\label{sec:architecture}

In Section~\ref{sec:method}, we omitted the conditioning on the target backbone $b_{1 : L}$ and molecular context $c$ to develop a flow for categorical data. We now restore these conditions to sample a sequence $y_{1 : L}$ from the joint distribution $P(y_{1 : L} \mid b_{1 : L} , c)$. The state $x_{\alpha}$ contains a probability vector over residue identities for each position. The coefficient $\alpha$ runs from $0$ at the initial noise to $1$ at the final sequence, where each vector identifies a single residue.

\subsection{Architecture and geometry}

We adapt the encoder-decoder architecture of LigandMPNN~\citep{dauparas2025atomic}, illustrated in Figure~\ref{fig:overview}. The encoder operates on a graph of residues and context atoms. Each residue forms one node, represented by its four backbone atoms (N, $\mathrm{C}_{\alpha}$, C, O). We retain context atoms within 12~Å of any residue's $\mathrm{C}_{\alpha}$ and give each retained atom its own node. Each residue (resp. context) node receives edges from up to 31 (resp. 32) neighboring residues and 16 neighboring context atoms. Edges connect nodes at most 16~Å apart, using $\mathrm{C}_{\alpha}$ coordinates for residues.

Each edge describes the geometry of the interaction between two nodes. We choose to represent this geometry as the position of the sending node's atoms relative to the local frame of the receiving node. For residue nodes, the frame is centered at $\mathrm{C}_{\alpha}$, with its first axis pointing towards N and its second axis within the N-$\mathrm{C}_{\alpha}$-C plane. For context nodes, the frame is centered at the atom, but its orientation is borrowed from the closest residue. This frame-based representation is more general than a distance-based representation~\citep{dauparas2022robust,dauparas2025atomic,fry2026zeroshot}, as it preserves directions and orientations, while remaining invariant to rigid rotations and translations of the complex. In addition to geometry, edges carry the sequence position offset for residues on the same chain and one of five interaction types (same-chain residue-residue, cross-chain residue-residue, residue-context, context-residue, or context-context). Nodes carry the same features as a self-edge, plus the atomic number for context nodes.

Before entering the encoder, position features are lifted to higher-dimensional spaces by sine encoding~\citep{vaswani2017attention}, and categorical features are projected with learned embeddings. Then, in the encoder, node and edge features are processed in a series of 6 message-passing blocks. In each block, messages over the incoming edges of each node are aggregated using multi-head attention, rather than summation or averaging. As the resulting node and edge features only depend on the backbone $b_{1 : L}$ and context $c$, they can be computed only once and reused at each step during sampling.

In the decoder, we repeat this pattern almost identically, with the exception that context nodes are stripped from the graph, along with their incoming and outgoing edges. To embed the noisy state $x_{\alpha}$, we lift the log-likelihoods from Eq.~\eqref{eq:scaled-dirichlet-path}, centered across categories, and the log-corruption $\log (1 - \alpha)$. The learned state embeddings are added to the encoder's residue node features before entering the next 6 message-passing blocks. Finally, the decoder applies RMS normalization and projects the resulting node features to $K = 32$ logits per residue, targeting the AlphaFold3 vocabulary~\citep{abramson2024accurate}. Within this vocabulary, only the 20 standard amino-acid tokens and the unknown token are used.

\subsection{Data processing}\label{sec:data-processing}

\runin{Assemblies and quality filters}We build one training example per Protein Data Bank (PDB) entry. We read the first coordinate model from mmCIF and use the first annotated biological assembly, falling back to the asymmetric unit when the entry has no assembly annotation. We retain entries determined by X-ray diffraction or electron microscopy with a reported resolution of 9~Å or better. We require at most 64 protein chains, at least 20 observed amino-acid residues across the assembly, and at least 10 residues with a complete N, $\mathrm{C}_{\alpha}$, C, O backbone. Complete backbones must account for at least 25\% of the observed residues. We discard entries with more than 50\% unknown residue labels.

\runin{Sequences and molecular context processing}The target sequence concatenates the observed amino-acid residues of the polypeptide chains. We preserve their residue indices and chain membership and leave gaps where residues are absent from the coordinates. We map selenomethionine (MSE) to methionine (MET) and assign an unknown label (X) to non-standard amino-acids. From the other atoms in the assembly, we remove solvent and keep heavy atoms with a recognized atomic number. This includes nucleic acids, small molecules, ions, and free amino acids that are not part of a polypeptide chain.

\runin{Sequence clustering and sampling weights}We cluster the PDB SEQRES sequences using MMseqs2~\citep{steinegger2017mmseqs2} with a minimum sequence identity of 40\% and bidirectional alignment coverage of 80\%. We use the full SEQRES records for clustering so that chains with unresolved regions are compared using their reported sequences. We map each physical chain in a retained assembly to its cluster using the PDB identifier and author chain identifier. Chains without a match are treated as singletons. The retained corpus contains 797440 chain records in 227643 assemblies. Of these chains, 797292 map to 51195 clusters and 148 are singletons without a cluster assignment. The size of a cluster counts distinct PDB entries, so symmetry copies in one assembly do not inflate it. To reduce the influence of overrepresented families, we sample training assemblies with replacement with weight inversely proportional to the mean cluster size of their constituent chains.

\runin{Time splits}We split entire PDB entries by the initial public release date of their structure model. During initial development, we train on entries released before 30 September 2021, and validate design choices and tune hyperparameters on entries released until 13 January 2023. For the final model, we train on all 179888 assemblies released before 1 January 2023. Of the 1172 complexes in the FoldBench interfaces benchmark, 817 share at least one chain cluster with the training set. We found no overlap for the remaining 355.

We compare training data and backbone noise across the evaluated checkpoints in Appendix~\ref{app:training-comparison}.

\subsection{Training}\label{sec:training}

We train each InverseFlow model from scratch for 262144 gradient updates on 8 NVIDIA H100 GPUs using bfloat16 mixed precision, for a total of 50-60 GPU-hours. Each GPU processes 16 assemblies per update, for a global batch of 128. For each assembly in the batch, we drop residues with incomplete N, $\mathrm{C}_{\alpha}$, C, or O coordinates. We then draw an anchor uniformly among the remaining residues and retain up to 1024 residues with the nearest $\mathrm{C}_{\alpha}$s. We keep context atoms within 12~Å of any retained $\mathrm{C}_{\alpha}$. We add independent Gaussian noise to the backbone coordinates with a standard deviation of either 0.1~Å for the main models or 0.02~Å for the backbone noise ablation.

For each batch element, we draw a single time $t \sim U(0 , 1)$, set $\alpha = \min (\alpha (t) , 1 - 10^{- 4})$ from Eq.~\eqref{eq:schedule}, and construct $x_{\alpha} = I(\alpha , x_{0} , x_{1})$ from the native target vertices $x_{1}$ and independent Dirichlet noise $x_{0} \sim p_{0}$. We compute the cross-entropy against the native identities $y_{1 : L}$ and average it over the retained residues of each assembly. We multiply each assembly's loss by $\min (100 , w(\alpha))$ and average over assemblies. This implements Eq.~\eqref{eq:loss} with the Fano weight capped near the endpoint.

For optimization, we use AdamW~\citep{loshchilov2019decoupled} with $(\beta_{1} , \beta_{2}) = (0.95 , 0.95)$ and $\epsilon = 10^{- 8}$. The learning rate increases linearly to $2 \times 10^{- 3}$ over the first 1024 updates and stays constant thereafter. We clip the global gradient norm at 10 and apply weight decay of 0.1 to weight matrices outside the embedding layers and output head. After the first 4096 updates, we track an exponential moving average (EMA) of the parameters with decay 0.9995. We save the averaged parameters every 16384 updates and use the final checkpoint for the main comparison.

\subsection{Inference}\label{sec:inference}

Given the target backbone $b_{1 : L}$ and molecular context $c$, we run the structure encoder once and reuse its output for every design and integration step for that complex. Each design starts with independent noise vectors $x_{0 , i} \sim \operatorname{Dir}(T^{- 2} \mathds{1})$ for $i = 1 , \ldots , L$, where $T > 0$ is the start temperature. Changing $T$ reweights the generated sequences while keeping the map from noise to sequence fixed. Empirically, lowering $T$ increases native sequence recovery and reduces diversity across designs for the same complex.

\begin{figure}[H]
  \centering
  \includegraphics[width=\linewidth,height=0.82\textheight,keepaspectratio]{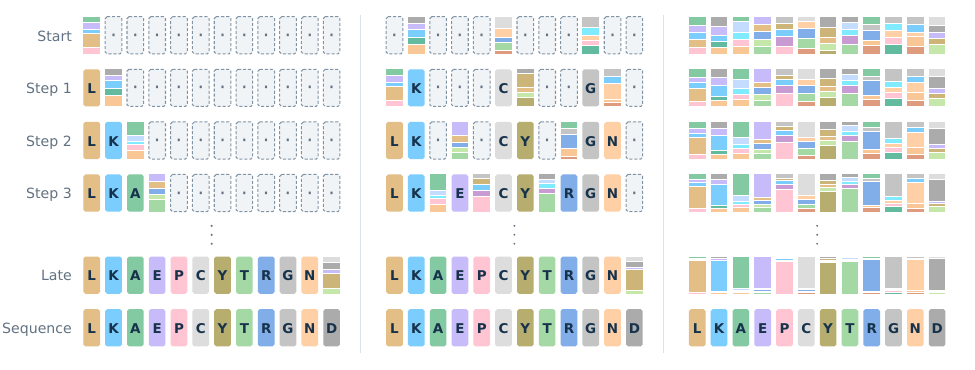}
  \caption{Illustration of three approaches to sequence generation. Each stack shows the five most probable amino acids out of 20, with their probabilities renormalized to sum to one. (Left) Autoregressive decoding samples one residue per step. (Middle) Masked discrete diffusion samples several residues in parallel. In both panels, stacks mark the positions to be sampled in the next update. (Right) Continuous flow matching updates every residue distribution at each step and assigns residue identities at the end.}
  \label{fig:decoding}
\end{figure}

We run Algorithm~\ref{alg:sampling} with the second-order solver ($m = 1$) and $N = 32$ steps. The integration boundaries are $\alpha_{n} = \alpha (\frac{n}{N})$ with $g(t) = t^{2}$ (Section~\ref{sec:schedule}). At each step, we mask the logits outside the 20 standard amino acids before applying the softmax and use the resulting posterior directly in the solver. Each solver step updates all residue states in parallel, as illustrated in Figure~\ref{fig:decoding}. Each residue retains a distribution over its candidate identities throughout integration, so a later update can change which amino acid is most likely. The number of sequential decoder evaluations is set by $N$ for any sequence length $L$.

\clearpage

\section{Experiments}\label{sec:experiments}

We evaluate InverseFlow on the 1172 complexes of the FoldBench interfaces benchmark~\citep{xu2025benchmarking}. We first compare sequence recovery at matched diversity and measure sensitivity to backbone perturbations. We then examine sequence properties, pair-recovery correlations, and refolding to the target backbone. Finally, we assess the trade-off between sampling accuracy and throughput.

In the main recovery-diversity comparison, we benchmark InverseFlow against ProteinMPNN~\citep{dauparas2022robust}, LigandMPNN~\citep{dauparas2025atomic}, and ADFLIP~\citep{yi2025allatom}. Unless otherwise specified, we use checkpoints trained with $0.1$~Å Gaussian coordinate noise for all four models. We also include an InverseFlow checkpoint trained without molecular context at the same noise level. ESM-IF1~\citep{hsu2022learning} and LASErMPNN~\citep{fry2026zeroshot} follow their own training protocols. We compare their recovery-diversity frontiers separately in Section~\ref{sec:robustness} and include them in the sequence properties, pair-recovery, refolding, and timing comparisons.

We supply the molecular context to models that accept it. We design all protein chains jointly when the model supports it, and one chain at a time otherwise (Table~\ref{tab:checkpoints}). We draw 64 designs per complex and sampling configuration. For ADFLIP, we use up to 8 adaptive updates followed by a non-greedy final step and sweep temperatures $T \in \{0.1 , 0.5 , 0.9\}$ and confidence thresholds $\tau \in \{0.5 , 0.9\}$. For the other methods, we sweep temperatures $T \in \{0.1 , 0.3 , 0.5 , 0.7 , 0.9 , 1\}$. Temperature acts on the initial noise in InverseFlow and on the residue probabilities in the autoregressive baselines. Unless otherwise specified, we use the second-order Adams-Bashforth solver (AB2) with 32 steps.

\subsection{Sequence recovery and diversity}\label{sec:protocol}

Recovery measures the fraction of residues that match the native sequence, averaged over designs. Diversity measures the fraction of residues that differ between two designs, averaged over pairs of distinct designs.

\par\vfill
\begin{anchoredfigure}
  \centering
  \includegraphics[width=\linewidth]{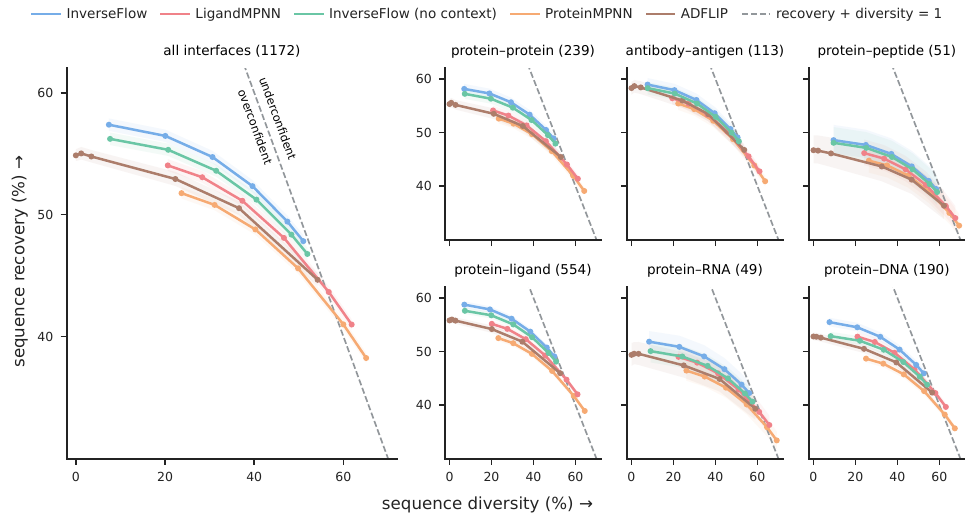}
  \caption{Native sequence recovery against diversity on the full benchmark and on each of the six interface splits. The dashed line marks equal native-design and design-design agreement. Shaded bands show pointwise 95\% bootstrap intervals over complexes. InverseFlow recovers more native residues than LigandMPNN and ADFLIP at matched diversity. The checkpoint trained without molecular context also improves on ProteinMPNN across interface splits.}
  \label{fig:recovery}
\end{anchoredfigure}

\clearpage

\noindent We average both metrics over complexes in proportion to the number of designed residues. As lower temperatures can raise recovery at the expense of diversity, we plot all sampling configurations for each method, both on the full benchmark and on each of its six interface splits.

We estimate uncertainty by resampling complexes within each cohort. We use 1000 bootstrap resamples. Shaded bands connect pointwise 95\% percentile intervals across plotted configurations. To compare methods at matched diversity, we linearly interpolate between neighboring frontier points over their shared diversity range. When reporting a gap range between two models, we give the minimum and maximum of that difference over their shared diversity range, unless specified otherwise.

At matched diversity on the full benchmark, InverseFlow recovers 1.6-2.3 percentage points (pp) more native residues than the leading baseline, LigandMPNN (Figure~\ref{fig:recovery}). The gap is largest for protein-protein and protein-ligand complexes. Trained without molecular context, InverseFlow also improves on ProteinMPNN across the six interface splits. At $T = 1$, InverseFlow lies close to the ``$\text{recovery} + \text{diversity} = 1$'' line. If the native sequence and the designs were independent draws from the same conditional distribution, the expected agreement between a design and the native sequence would equal that between two designs. Below the line, designs agree more often with one another than with the native sequence, indicating aggregate overconfidence. Above the line, designs agree more often with the native sequence than with one another, indicating aggregate underconfidence.

The recovery gains from molecular context are concentrated near the context atoms. Across all protein residues, providing molecular context improves recovery most for complexes with DNA or RNA (Figure~\ref{fig:recovery}). To localize the effect, we recompute recovery and diversity on residues with a native heavy atom within 5~Å of a small molecule, nucleotide, or metal.

\par\vfill
\begin{anchoredfigure}
  \centering
  \includegraphics[width=\linewidth,height=0.82\textheight,keepaspectratio]{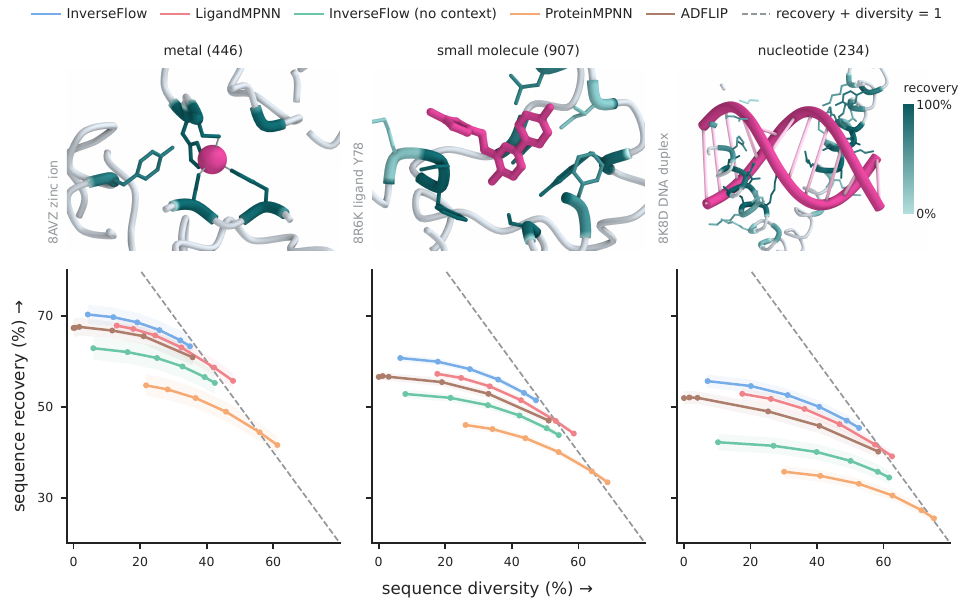}
  \caption{Recovery against diversity for residues within 5~Å of metals, small molecules, and nucleotides. Above each panel, a complex from the benchmark shows the context in magenta and the residues within 5~Å of it. Each residue is shaded by the share of InverseFlow designs that recover its native amino acid at $T = 1$. Shaded bands show pointwise 95\% bootstrap intervals over complexes. Molecular context improves recovery near the context atoms, with the largest gains around nucleotides. InverseFlow with context outperforms LigandMPNN at matched diversity in all three neighborhoods.}
  \label{fig:context-recovery}
\end{anchoredfigure}

\clearpage

\noindent A complex can contribute to more than one neighborhood. The difference between the two InverseFlow checkpoints grows in these neighborhoods, especially around nucleotides. InverseFlow with context also recovers more than LigandMPNN at matched diversity in all three neighborhoods (Figure~\ref{fig:context-recovery}).

\subsection{Robustness to backbone noise}\label{sec:robustness}

To assess sensitivity to backbone perturbations, we add independent Gaussian noise to each backbone coordinate at inference and measure how recovery changes relative to the unperturbed input across all 1172 complexes. We fix the temperature at 1 for InverseFlow and ESM-IF1 and at 0.7 for ProteinMPNN, LigandMPNN, and LASErMPNN, which roughly matches recovery across these baselines. For ADFLIP, we use temperature $T = 0.9$ and a confidence threshold of $0.5$. The low-noise checkpoints use $0.02$~Å training noise for InverseFlow and ProteinMPNN and $0.05$~Å for LigandMPNN. LASErMPNN perturbs residue frames instead of atom coordinates during training. ESM-IF1 adds  $0.1$~Å noise to predicted backbones, but not to experimental structures.

As observed in Figure~\ref{fig:backbone-noise}, recovery drops faster for the InverseFlow, ProteinMPNN, and LigandMPNN checkpoints trained with less backbone noise than for their $0.1$~Å counterparts. ADFLIP also retains more of its recovery as the perturbations grow, while recovery declines sharply for ESM-IF1 and LASErMPNN.

We therefore use the $0.1$~Å checkpoints in Figure~\ref{fig:recovery}. We compare ESM-IF1 and LASErMPNN with the low-noise InverseFlow, ProteinMPNN, and LigandMPNN checkpoints on unperturbed backbones in Appendix~\ref{app:unperturbed-backbones} (Figure~\ref{fig:low-training-noise}). At matched diversity on the full benchmark, the low-noise InverseFlow checkpoint with context improves recovery by about 2-3 pp over ESM-IF1 and 3-4 pp over LASErMPNN.

\begin{anchoredfigure}
  \centering
  \includegraphics[width=\linewidth,height=0.82\textheight,keepaspectratio]{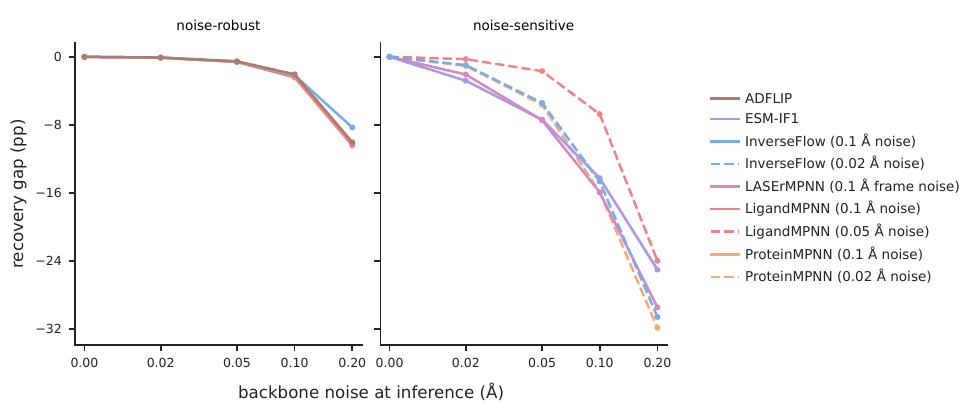}
  \caption{Sequence recovery gap across all 1172 FoldBench complexes, computed as recovery with added backbone noise minus recovery on unperturbed backbones for each checkpoint. Shaded bands show pointwise 95\% bootstrap intervals from resampling the same complexes at each noise level and at zero noise. The more robust checkpoints (left) retain more of their recovery as the input backbone is perturbed than the more sensitive models and checkpoints (right).}
  \label{fig:backbone-noise}
\end{anchoredfigure}

\subsection{Backbone-based sequence properties}\label{sec:physicality}

We next ask how closely the designs reproduce native burial and charge patterns on the target backbone. At $T = 1$, InverseFlow produces sequences whose hydrophobic burial, charge burial, and charge pairing are close to those of the native sequences (Figure~\ref{fig:physicality}). The three properties vary with recovery, and higher recovery can move them away from the native values. At matched recovery, InverseFlow's charge pairing is about as close to the native value as that of ProteinMPNN and LigandMPNN. ADFLIP shows larger differences in charge pairing across its sampling configurations.

We measure these properties on the target backbone, using the same geometry for every design. We measure burial by half-sphere exposure~\citep{hamelryck2005amino}, counting other $\mathrm{C}_{\alpha}$ atoms within 13~Å in the half-sphere facing the side chain. We orient the half-sphere along the ideal tetrahedral $\mathrm{C}_{\alpha}$-$\mathrm{C}_{\beta}$ direction inferred from N, $\mathrm{C}_{\alpha}$, and C. Hydrophobic burial is the mean count for hydrophobic residues (AVILMFWY) minus that for polar residues (STNQDEKRH). Charge burial is the mean count for charged residues (KRDE) minus that for all standard residues. Charge pairing is the number of like charges minus the number of opposite charges within 13~Å of each charged residue, averaged over charged residues. For each property, we take the median over designs for each complex and then the median across complexes, giving each complex equal weight. We compute the same median for the native sequences and show it as a horizontal reference.

\begin{anchoredfigure}
  \centering
  \includegraphics[width=\linewidth,height=0.82\textheight,keepaspectratio]{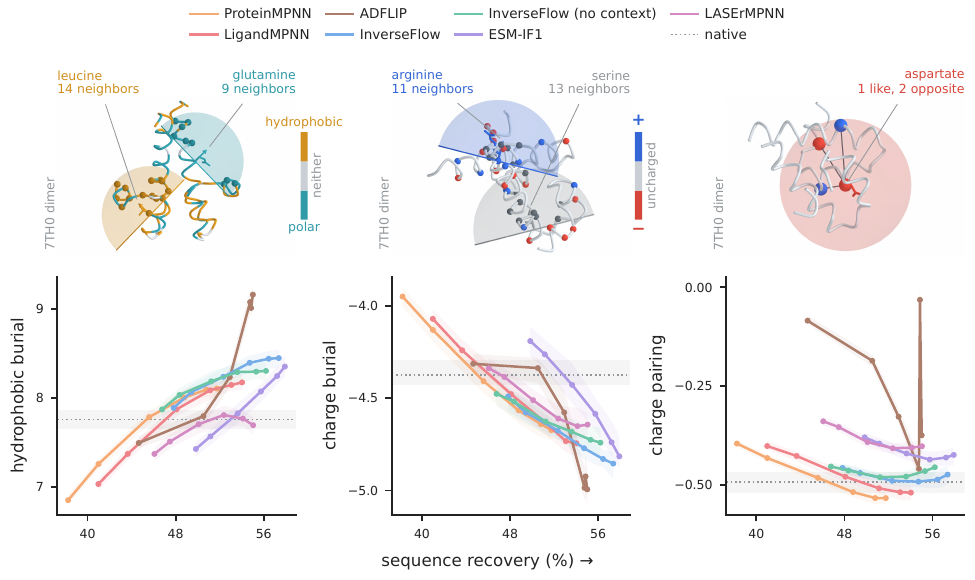}
  \caption{Hydrophobic burial, charge burial, and charge pairing against sequence recovery on the full benchmark. Above the panels, the complex shows what each property counts. For both burial, each half-sphere holds the $\mathrm{C}_{\alpha}$ atoms within 13~Å in front of a residue's side chain. For charge pairing, the sphere holds the $\mathrm{C}_{\alpha}$ atoms of charged residues within 13~Å. Horizontal lines mark the corresponding native values. Shaded bands show pointwise 95\% bootstrap intervals over complexes. The three sequence properties are close to their native references for InverseFlow at $T = 1$. At high recovery, the burial properties tend to depart from their native values.}
  \label{fig:physicality}
\end{anchoredfigure}

\subsection{Pair recovery correlation}\label{sec:pair-recovery}

To complement these aggregate measurements, we check whether designs tend to recover nearby residues together. For each residue pair, we compute the correlation of the binary recovery indicators across designs and group pairs by their $\mathrm{C}_{\alpha}$ distance. Within each distance bin, we average over all eligible pairs and assign zero correlation to pairs for which either indicator is constant.

For pairs within 8~Å, InverseFlow has similar correlations to LigandMPNN and ESM-IF1 at matched recovery, above ProteinMPNN and below LASErMPNN (Figure~\ref{fig:pair-recovery}). This indicates that, despite parallel decoding, InverseFlow tends to recover native residues at nearby positions together. LASErMPNN~\citep{fry2026zeroshot} decodes side-chain dihedral angles alongside residue identities and conditions later predictions on both, which may explain its stronger short-range correlations. Conversely, ADFLIP shows little correlation even within 8~Å. The correlations are close to zero beyond 16~Å for all models.

\clearpage

\begin{anchoredfigure}
  \centering
  \includegraphics[width=\linewidth,height=0.82\textheight,keepaspectratio]{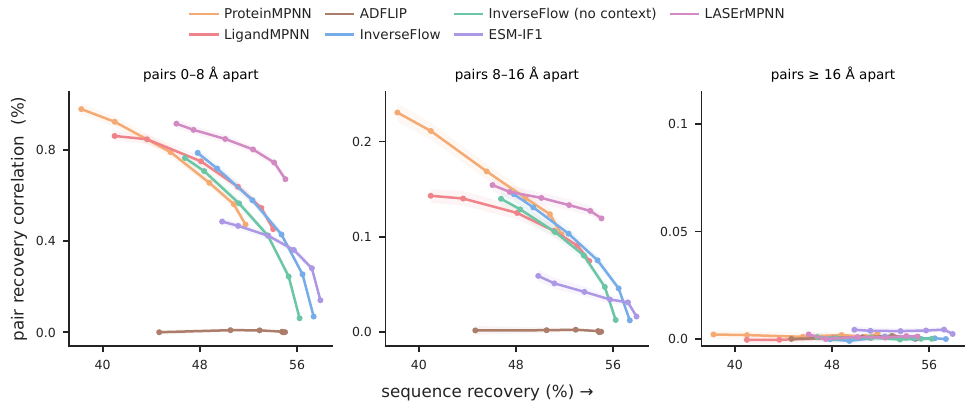}
  \caption{Pair-recovery correlation against sequence recovery, with one panel per bin of $\mathrm{C}_{\alpha}$ distance. Shaded bands show pointwise 95\% bootstrap intervals over complexes. Nearby residues tend to be recovered together more. Within 8~Å and at comparable recovery, InverseFlow is close to LigandMPNN and ESM-IF1. Beyond 16~Å, pair-recovery correlations are close to zero for all models.}
  \label{fig:pair-recovery}
\end{anchoredfigure}

\subsection{Structural self-consistency}\label{sec:refolding}

To assess structural self-consistency, we refold 4 designs per complex and sampling configuration with ESMFold2-Fast~\citep{candido2026language}, supplying all designed chains and the molecular context.

\par\vfill
\begin{anchoredfigure}
  \centering
  \includegraphics[width=\linewidth]{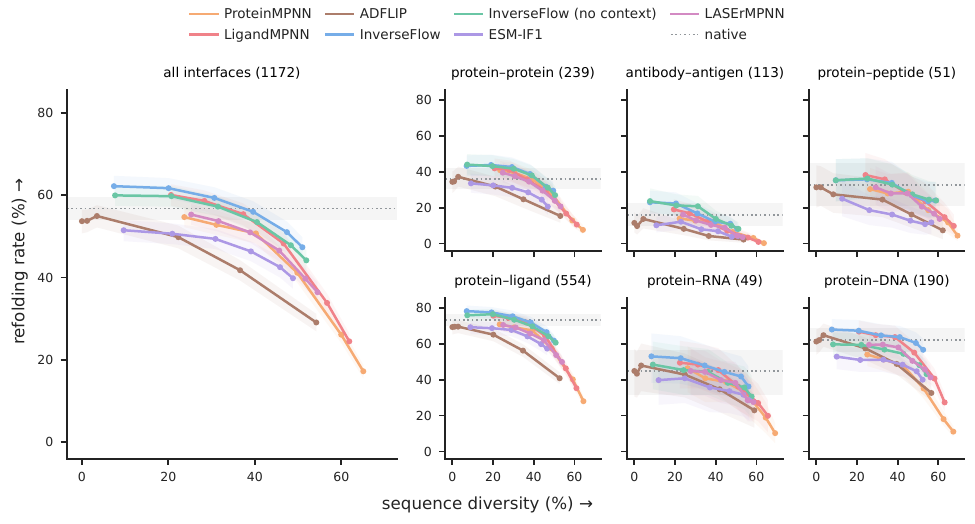}
  \caption{Refolding rate against sequence diversity on the full benchmark and on each interface split. Horizontal lines mark the native refolding rates. Shaded bands show pointwise 95\% bootstrap intervals over complexes. On all interfaces, more InverseFlow designs refold to the target backbone than LigandMPNN or ADFLIP designs at matched diversity. Even native sequences refold at very different rates across interface types, illustrating the influence of the folding oracle.}
  \label{fig:refolding}
\end{anchoredfigure}

\clearpage

\noindent The refolding rate is the fraction of designs whose refolded backbone is within 2~Å RMSD of the target after rigid alignment and matching symmetric chains. We compute the refolding rate per complex and average it across complexes with equal weight.

As diversity increases, the refolding rate generally falls for all methods (Figure~\ref{fig:refolding}). At matched diversity on the full benchmark, InverseFlow improves the refolding rate by 1.2-5.3 pp over LigandMPNN. We apply the same refolding protocol to the native sequences, shown as horizontal references in Figure~\ref{fig:refolding}. The folding oracle achieves a refolding rate of 57\% on the native sequences. This rate varies from 73\% on protein-ligand complexes to 16\% on antibody-antigen complexes. Thus, even for sequences known to adopt the target structure, a low refolding rate can reflect limitations of the folding oracle. This makes refolding self-consistency a poor standalone measure of design quality.

\subsection{Sampler accuracy and throughput}

To test how step count affects recovery and diversity, sequence properties, and pair-recovery correlations, we sample the same checkpoint with Euler ($m = 0$) and AB2 ($m = 1$) at 8, 16, and 32 steps, using 256-step Euler as the reference (Figure~\ref{fig:sampling}). Each point is a different start temperature. The recovery-diversity frontiers differ little. With coarse steps, however, charge pairing moves away from the native values and close-pair recovery correlations fall below those of the reference. These deviations are smaller with AB2 than with Euler, and at 32 steps AB2 reaches the reference on both metrics. We use 32 steps for the main comparison on this basis.

We report wall-clock times for generating 64 designs on a single H100 GPU in Table~\ref{tab:runtime}. We use the main InverseFlow checkpoint and compare against all baselines on the inputs they support. For the single-target timings, we use temperature $T = 0.9$ and confidence threshold $\tau = 0.9$ for ADFLIP and temperature $T = 1$ for the other methods. At 32 steps, InverseFlow runs faster than ProteinMPNN and LigandMPNN on 8WT6 and 8UXT-A, with similar runtimes on the shorter targets. Across the full FoldBench interfaces benchmark, where constant costs (library imports, model loading, kernel optimization, ...) are amortized, InverseFlow with 32 steps averages 0.39 GPU-hours per sampling configuration, compared with 1.17 for both ProteinMPNN and LigandMPNN. The other baselines use about 30-300 times as much GPU time per sampling configuration.

\par\vfill
\begin{anchoredfigure}
  \centering
  \includegraphics[width=\linewidth,height=0.82\textheight,keepaspectratio]{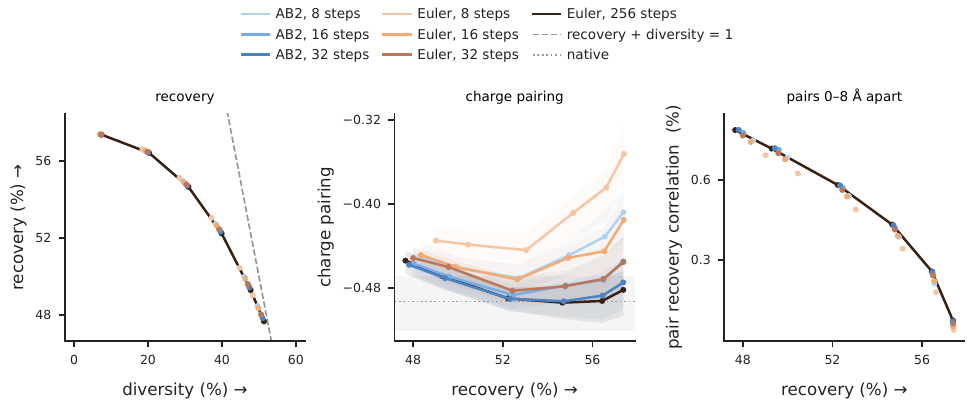}
  \caption{From left to right, recovery against diversity, charge pairing against recovery, and pair-recovery correlation within 8~Å against recovery, for Euler and AB2 at several step counts. Shaded bands in the middle panel show pointwise 95\% bootstrap intervals over complexes. Recovery-diversity frontiers change little as we reduce the number of solver steps. Charge pairing and short-range recovery correlations are more sensitive, and AB2 approaches the 256-step Euler reference on both by 32 steps, while Euler lags behind.}
  \label{fig:sampling}
\end{anchoredfigure}

\clearpage

\begin{table}[H]
  \setlength{\abovecaptionskip}{0pt}
  \setlength{\belowcaptionskip}{8pt}
  \centering
  \small
  \caption{Wall-clock time in seconds to generate 64 designs on the complexes 7FW3 (133 residues) and 8WT6 (1246 residues, 4873 context atoms), and the monomers 8DP9-A (133 residues) and 8UXT-A (1414 residues). Single-target times include library imports and model loading in a fresh invocation on a single H100 GPU. We report the minimum time across five invocations for each target and model. The last two columns report the total GPU-hours to generate 64 designs per target, averaged over six sampling configurations for each FoldBench benchmark. The timings exclude refolding and metric computation.}
  \label{tab:runtime}
  \setlength{\tabcolsep}{5pt}
  \begin{tabular}{@{}l|rrrr|rr@{}}
    \toprule
    Method & 7FW3 & 8WT6 & 8DP9-A & 8UXT-A & all interfaces & all monomers \\
    \midrule
    InverseFlow (8 steps) & 5.6 & 7.8 & 4.8 & 8.0 & 0.15 & --- \\
    InverseFlow (16 steps) & 5.5 & 8.4 & 5.2 & 8.8 & 0.22 & --- \\
    InverseFlow (32 steps) & 5.5 & 11.8 & 5.6 & 12.7 & 0.39 & 0.15 \\
    ProteinMPNN & 5.3 & 17.4 & 4.8 & 13.6 & 1.17 & 0.35 \\
    LigandMPNN & 4.3 & 16.4 & 4.2 & 15.5 & 1.17 & 0.34 \\
    ADFLIP (8 steps) & 401.5 & 2342.5 & 245.9 & 732.5 & 105.60 & 21.43 \\
    ESM-IF1 & 153.6 & 1499.1 & 173.2 & 555.5 & 112.00 & 6.97 \\
    LASErMPNN & 17.3 & 97.7 & 15.6 & 101.4 & 10.90 & 1.82 \\
    InverseFoldDir (32 steps) & --- & --- & 179.2 & 427.3 & --- & 5.23 \\
    \bottomrule
  \end{tabular}
\end{table}

\clearpage

\section{Related work}\label{sec:related}

\runin{Inverse folding}To our knowledge, \citet{ingraham2019generative} are the first to design protein sequences conditioned on backbone graphs. As many of the following approaches, they assign residue identities autoregressively. GVP-GNN~\citep{jing2021learning}, ProteinMPNN~\citep{dauparas2022robust} and ESM-IF1~\citep{hsu2022learning} also decode sequences autoregressively from the backbone. LigandMPNN~\citep{dauparas2025atomic} includes surrounding atoms in the condition, making it a direct baseline for InverseFlow. Chroma~\citep{ingraham2023illuminating} and LASErMPNN~\citep{fry2026zeroshot} predict side-chain conformations during autoregressive decoding.

A parallel line of work uses discrete diffusion to design protein sequences. GraDe-IF~\citep{yi2023graph} and MapDiff~\citep{bai2025maskpriorguided} denoise amino-acid sequences given a backbone. \citet{yang2023fast} adapt ProteinMPNN to choose residues in parallel and sample in a fixed number of network evaluations. ADFLIP~\citep{yi2025allatom} frames the generative process as discrete flow matching to design sequences given a backbone and its molecular context. To reduce computational cost, discrete samplers commit several residues in the same step, ignoring dependencies between them~\citep{lezama2023discrete,liu2025discrete}. In standard masked samplers, committed residues cannot be revised~\citep{wang2025remasking}. Like these methods, InverseFlow updates residues in parallel, but evolves their probabilities continuously on the simplex, so that no residue is committed before the final step.

Concurrent with this work, InverseFoldDir~\citep{tartici2026inverse} applies continuous Dirichlet flow matching on the amino-acid simplex. The released model takes the backbone of a single protein chain as its sole input. On FoldBench monomers (Appendix~\ref{app:monomers}), InverseFoldDir has the lowest native sequence recovery, and five of the six other baselines achieve higher refolding rates at greater diversity than every InverseFoldDir configuration. We find the absence of comparisons at matched diversity in InverseFoldDir's preprint concerning given its poor performance on FoldBench monomers.

\runin{Categorical flow matching}Continuous flow matching for categorical data requires choosing a representation for the categories and a probability path from noise to data. Dirichlet FM~\citep{stark2024dirichlet} represents categorical variables as points on the simplex, defines conditional Dirichlet paths with full support on the open simplex, and evaluates the corresponding velocity fields numerically. We adopt the same representation, but propose a simple interpolant that retains the same support and gives a closed-form velocity (Section~\ref{sec:interpolant}). Fisher FM~\citep{davis2024fisher} represents probabilities by their square roots and traces geodesics on the sphere. \citet{williams2026simplextoeuclidean} learn the flow in Euclidean log-ratio coordinates, which requires dequantizing the categorical targets into the open simplex.

Assignment flows were introduced for image labeling as coupled replicator equations on a product of simplices~\citep{astrom2017image,savarino2024geometric}. \citet{boll2025generative} apply these dynamics for categorical generation and construct conditional paths from exponential maps on the assignment manifold. Given the same initial state $x_{0}$ and target $x_{1}$, our interpolant in Eq.~\eqref{eq:assignment-interpolant} traces the same curve as their map, up to a change of time. Perhaps surprisingly, we arrive at this formulation from standard Euclidean operations in place of exponential maps and tangent-space constructions. In addition, we learn the categorical posterior by cross-entropy and recover the flow field \eqref{eq:flow-velocity} from it, whereas \citet{boll2025generative} learn the field by Riemannian flow matching. Gumbel-Softmax FM~\citep{tang2025gumbelsoftmax} shares our cross-entropy objective, but rescales the entire logit vector over time in their interpolant. Conversely, our assignment interpolant offsets only the target logit, preserving the probability ratios between non-target categories. At inference, \citet{tang2025gumbelsoftmax} drop the Gumbel noise from their velocity. In logit coordinates, the resulting velocity is proportional to the target vertex, as in Eq.~\eqref{eq:conditional-velocity}, with a different time factor. For the assignment interpolant, this form follows directly from differentiation for any initial state $x_{0}$.

A defining characteristic of our formulation is how directly it leads to a higher-order solver. Writing the velocity in log-coordinates isolates a known time factor, leaving only the posterior prediction to extrapolate (Section~\ref{sec:sampling}). Higher-order solvers for diffusion models and continuous data, including DPM-Solver(++)~\citep{lu2022dpmsolver,lu2025dpmsolver} and DEIS~\citep{zhang2023fast}, similarly treat the known parts of the dynamics analytically and approximate the network predictions. Our multi-step solver is closest to $t$AB-DEIS~\citep{zhang2023fast} in how it reuses network evaluations from previous steps.

\section{Discussion}\label{sec:discussion}

At matched diversity on FoldBench, InverseFlow improves both native sequence recovery and refolding rate over LigandMPNN~\citep{dauparas2025atomic} while using less inference compute than the baselines across the benchmark. A comparison at a single temperature can favor a method that achieves higher recovery at the cost of producing more similar designs. Sweeping the temperature for each checkpoint requires substantially more compute, but the resulting curves let us compare models across diversity levels. At temperature $T = 1$, InverseFlow samples are close to native sequences on several aggregate properties, including hydrophobic burial and charge pairing. This is consistent with the model lying close to the $\text{recovery} + \text{diversity} = 1$ line in Figure~\ref{fig:recovery}, which indicates that designs agree with native sequences about as often as they agree with one another. At low temperatures, all models fall well below this line, indicating overconfidence.

Whether higher native sequence recovery translates into greater stability or better function remains an open question. Previous studies use refolding to screen designs before experimental testing~\citep{dauparas2022robust,wicky2022hallucinating,watson2023novo}. Their results leave open how often designs rejected by these screens would have succeeded experimentally. Our native-sequence controls in Section~\ref{sec:refolding} illustrate how refolding can miss sequences known to adopt the target structure: only 16\% of native sequences pass on antibody-antigen complexes, compared with 73\% on protein-ligand complexes. The accuracy of the folding oracle is therefore a bottleneck for interpreting refolding rates. In a retrospective analysis of experimentally tested designs, \citet{korbeld2026limitations} show that the ability of refolding metrics to predict experimental success depends on the folding oracle, its settings, and the dataset. Establishing whether the recovery and refolding gains we observe translate into better designs will require experimental validation.

Another confounding factor we expose (Section~\ref{sec:robustness}) is how sensitive the models are to backbone displacements. A model trained with less backbone noise can recover more native residues on unperturbed experimental structures, but lose that advantage as perturbations grow. This matters when designing sequences for synthetic backbones produced by a folding model~\citep{dauparas2022robust}. More generally, the models we compare differ in decoding scheme, architecture, parameter count, and training data. The architecture ablation we conduct in Appendix~\ref{app:architecture-ablation} validates some of our design choices, but isolating the contribution of each component would require further controlled comparisons. Nevertheless, InverseFlow, LigandMPNN and ADFLIP have PDB deposition cutoffs only four days apart (Appendix~\ref{app:training-comparison}), making their comparison fairer.

A hidden limitation of InverseFlow's continuous representation is that it does not, out of the box, support sequence inpainting -- where some residue identities are known and the remaining residues are sampled conditionally -- like autoregressive alternatives. Extending InverseFlow to this task would either require explicit network conditioning or a form of inference-time guidance~\citep{ho2022classifierfree,stark2024dirichlet,tang2025gumbelsoftmax}. On the other hand, it should be straightforward to adapt ProteinMPNN's~\citep{dauparas2022robust} approach of aggregating predictions across multiple backbone conformations to design a single sequence compatible with all of them.

We also believe that guiding a folding model at inference toward structures that better match the input sequence using an inverse-folding model is an important research direction, and a potential application of InverseFlow. In that spirit, Mosaic~\citep{boyd2025minibinder} uses an inverse-folding model to score sequence-structure compatibility during optimization. GuideFlip~\citep{yi2026novo} couples discrete sequence generation with structure prediction, while Protein Hunter~\citep{cho2025protein} alternates between the two. \citet{boyd2026teaching} also include this score in the reward used to post-train BoltzGen. These studies suggest that inverse-folding models are reliable judges of sequence-structure compatibility. We argue that a natural extension to this line of work is to use an accurate inverse folding model, such as InverseFlow, to enrich experimental structural databases with synthetic sequence labels or assign labels to synthetic backbones.

From the perspective of efficiency, we find in Section~\ref{sec:sampling} that reducing the number of solver steps has little effect on the recovery-diversity frontiers, whereas short-range interaction metrics are more sensitive. At the same step count, the proposed Adams-Bashforth solver sits close to a 256-step reference. This suggests that coarse integration preserves the marginal distribution of each residue, but changes how they tend to appear jointly. On the other hand, ADFLIP shows little to no pair-recovery correlation even within 8~Å across the sampling configurations we tested. These results illustrate how few-step discrete denoising can struggle to capture dependencies between tokens~\citep{feng2025theoretical}.

Beyond proteins, the proposed assignment interpolant and its higher-order sampler can be applied directly to other categorical modalities, including text. Continuous diffusion language models have needed substantially more training compute to match autoregressive models on text~\citep{yang2026continuous}. Whether our approach can match autoregressive language models at comparable compute, and whether few-step sampling remains accurate with their larger vocabularies, remain open questions.

\makeatletter
\if@accepted
\subsubsection*{Acknowledgments}

The authors would like to acknowledge Rhydian Windsor, Peter Mernyei, Millie Zhao, Priyanka Seth, Louis Blair, Gillian Davis, and the wider AI \& Robotics team for their help and collaboration in releasing this project. We thank Barnabas Kadar, Aimee Matika, Nino Mumladze, and Tony To for PDB data ingestion, and Liam Steadman, Jade Hartley, Sheldon Tsen, and Paul Williams for operations support. We thank Danilo Jimenez Rezende, Matej Macak, Sam Pellock, and Kiarash Jamali for their scientific advice and insightful discussions.
\fi
\makeatother

\clearpage

\bibliographystyle{tmlr}
\bibliography{library}

\clearpage

\appendix
\setcounter{figure}{0}
\renewcommand{\thefigure}{S\arabic{figure}}
\renewcommand{\theHfigure}{supp.\arabic{figure}}
\renewcommand{\thetable}{S\arabic{table}}

\section{Training data and checkpoints}\label{app:training-comparison}

InverseFlow and LigandMPNN were trained on PDB structures deposited up to nearly the same date. The latest depositions in their training sets are four days apart (Table~\ref{tab:training-data}). ADFLIP uses the same PDB collection as LigandMPNN. ProteinMPNN and LigandMPNN retain structures at 3.5~Å resolution or better and limit assemblies to fewer than 10000 and 6000 residues, respectively. LigandMPNN clusters sequences at 30\% identity and 80\% coverage with MMseqs2. LASErMPNN uses protonated PDB structures deposited until 8 November 2023 and pretrains its ligand encoder on SPICE~\citep{eastman2023spice}. ESM-IF1 augments 16153 experimental chains from CATH v4.3~\citep{sillitoe2021cath} with 12 million AlphaFold2~\citep{jumper2021highly} predictions of UniRef50~\citep{magrane2010uniprot} sequences. InverseFoldDir augments CATH v4.2 with structures from AlphaFoldDB. The CATH dates in Table~\ref{tab:training-data} are the PDB snapshot dates for each CATH version.\footnote{\url{https://www.cathdb.info/wiki/doku/?id=release_notes}} The AlphaFoldDB date is the release underlying the clusters used by InverseFoldDir.\footnote{\url{https://www.ebi.ac.uk/jdispatcher/blog/2022-07-28-new-afdb-release} and \url{https://doi.org/10.1038/s41586-023-06510-w}} AlphaFold2 was trained on experimental PDB structures released through 30 April 2018 and on its own predictions for unlabeled sequences~\citep{jumper2021highly}.

\begin{table}[H]
  \setlength{\abovecaptionskip}{0pt}
  \setlength{\belowcaptionskip}{8pt}
  \centering
  \small
  \caption{Training data and PDB dates for the evaluated checkpoints.}
  \label{tab:training-data}
  \setlength{\tabcolsep}{5pt}
  \begin{tabular}{@{}lllll@{}}
    \toprule
    Model & Experimental data & PDB deposition & PDB release & Additional data \\
    \midrule
    \textbf{InverseFlow} & PDB & 20 Dec 2022 & 28 Dec 2022 & --- \\
    ProteinMPNN & PDB & --- & 02 Aug 2021 & --- \\
    LigandMPNN & PDB & 16 Dec 2022 & 11 Jan 2023 & --- \\
    ADFLIP & PDB & 16 Dec 2022 & 11 Jan 2023 & --- \\
    ESM-IF1 & CATH v4.3 & --- & 01 Jul 2019 & AF2 predictions of UniRef50 \\
    LASErMPNN & Protonated PDB & 08 Nov 2023 & --- & SPICE \\
    InverseFoldDir & CATH v4.2 & --- & 01 Jul 2017 & Filtered AFDB v3 \\
    \bottomrule
  \end{tabular}
\end{table}

\begin{table}[H]
  \setlength{\abovecaptionskip}{0pt}
  \setlength{\belowcaptionskip}{8pt}
  \centering
  \small
  \caption{Model and checkpoint characteristics.}
  \label{tab:checkpoints}
  \setlength{\tabcolsep}{5pt}
  \begin{tabular}{@{}lrcccl@{}}
    \toprule
    Model & Params (M) & Input & Output & Decoding & Backbone noise (Å) \\
    \midrule
    InverseFlow & 5.05 & \makebox[14pt][l]{\emoji{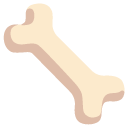}}\makebox[14pt][l]{\emoji{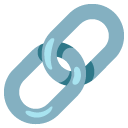}}\makebox[14pt][l]{\emoji{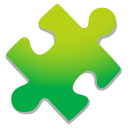}} & \makebox[14pt][l]{\emoji{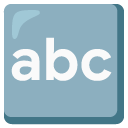}}\makebox[14pt][l]{\emoji{chain}}\makebox[14pt][l]{} & \makebox[14pt][l]{\emoji{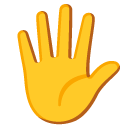}}\makebox[14pt][l]{\emoji{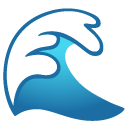}} & 0.1 per coordinate \\
    ProteinMPNN & 1.66 & \makebox[14pt][l]{\emoji{backbone}}\makebox[14pt][l]{\emoji{chain}}\makebox[14pt][l]{} & \makebox[14pt][l]{\emoji{sequence}}\makebox[14pt][l]{\emoji{chain}}\makebox[14pt][l]{} & \makebox[14pt][l]{\emoji{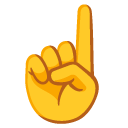}}\makebox[14pt][l]{\emoji{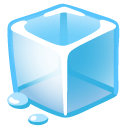}} & 0.1 per coordinate \\
    LigandMPNN & 2.62 & \makebox[14pt][l]{\emoji{backbone}}\makebox[14pt][l]{\emoji{chain}}\makebox[14pt][l]{\emoji{context}} & \makebox[14pt][l]{\emoji{sequence}}\makebox[14pt][l]{\emoji{chain}}\makebox[14pt][l]{} & \makebox[14pt][l]{\emoji{sequential}}\makebox[14pt][l]{\emoji{discrete}} & 0.1 per coordinate \\
    ADFLIP & 3.97 & \makebox[14pt][l]{\emoji{backbone}}\makebox[14pt][l]{\emoji{chain}}\makebox[14pt][l]{\emoji{context}} & \makebox[14pt][l]{\emoji{sequence}}\makebox[14pt][l]{\emoji{chain}}\makebox[14pt][l]{} & \makebox[14pt][l]{\emoji{parallel}}\makebox[14pt][l]{\emoji{discrete}} & 0.1 per coordinate \\
    ESM-IF1 & 141.66 & \makebox[14pt][l]{\emoji{backbone}}\makebox[14pt][l]{\emoji{chain}}\makebox[14pt][l]{} & \makebox[14pt][l]{\emoji{sequence}}\makebox[14pt][l]{}\makebox[14pt][l]{} & \makebox[14pt][l]{\emoji{sequential}}\makebox[14pt][l]{\emoji{discrete}} & 0.1 on predicted backbones \\
    LASErMPNN & 20.60 & \makebox[14pt][l]{\emoji{backbone}}\makebox[14pt][l]{\emoji{chain}}\makebox[14pt][l]{\emoji{context}} & \makebox[14pt][l]{\emoji{sequence}}\makebox[14pt][l]{\emoji{chain}}\makebox[14pt][l]{\emoji{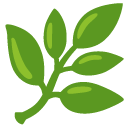}} & \makebox[14pt][l]{\emoji{sequential}}\makebox[14pt][l]{\emoji{discrete}} & 0.1 per residue \\
    InverseFoldDir & 9.59 & \makebox[14pt][l]{\emoji{backbone}}\makebox[14pt][l]{}\makebox[14pt][l]{} & \makebox[14pt][l]{\emoji{sequence}}\makebox[14pt][l]{}\makebox[14pt][l]{} & \makebox[14pt][l]{\emoji{parallel}}\makebox[14pt][l]{\emoji{continuous}} & 0.25 base scale \\
    \bottomrule
  \end{tabular}
  \par\smallskip
  {\footnotesize
    \emoji{backbone}~backbone\quad \emoji{context}~molecular context\quad \emoji{sequence}~sequence\quad \emoji{chain}~multichain input or joint output\quad \emoji{sidechains}~side-chain torsions\par
    \emoji{sequential}~sequential\quad \emoji{parallel}~parallel\quad \emoji{discrete}~discrete\quad \emoji{continuous}~continuous\par
  }
\end{table}

\clearpage

\section{Recovery on unperturbed backbones}\label{app:unperturbed-backbones}

\begin{figure}[!bp]
  \centering
  \includegraphics[width=\linewidth,height=0.82\textheight,keepaspectratio]{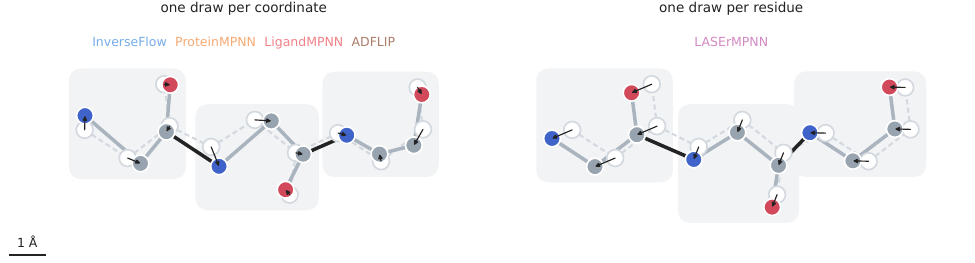}
  \caption{Three residues, each in a grey box, before (open circles, dashed bonds) and after (filled circles) one draw of training backbone noise with a 0.1~Å standard deviation. The shifts are drawn three times their size; the residues before the noise are to scale. A draw per coordinate moves each atom on its own and changes the shape of each residue. A draw per residue moves all the atoms of a residue together: each residue keeps its shape, and only the bonds (dark) and angles between the residues change.}
  \label{fig:training-noise}
\end{figure}

We compare recovery and diversity on the unperturbed backbones of all FoldBench interfaces using the sampling configurations in Section~\ref{sec:experiments}. For InverseFlow, ProteinMPNN, and LigandMPNN, we use the low-noise checkpoints described in Section~\ref{sec:robustness}. Figure~\ref{fig:training-noise} illustrates what one draw of training backbone noise per coordinate or per residue (Table~\ref{tab:checkpoints}) does to the backbone geometry.

\begin{figure}[!bp]
  \centering
  \includegraphics[width=\linewidth,height=0.82\textheight,keepaspectratio]{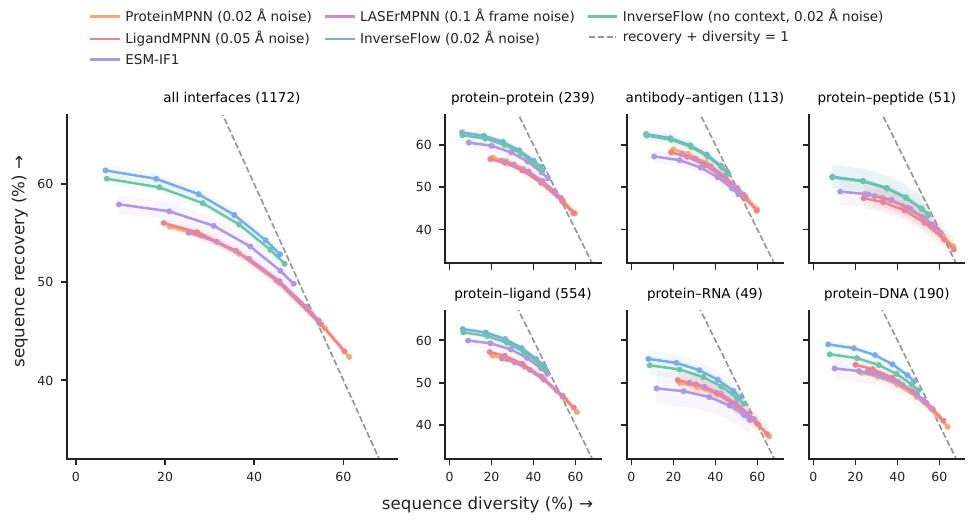}
  \caption{Recovery against diversity on unperturbed backbones for the models and checkpoints that are more sensitive to backbone noise. Shaded bands show pointwise 95\% bootstrap intervals over complexes. On unperturbed backbones, InverseFlow with molecular context recovers more native residues than ESM-IF1 and LASErMPNN at the same diversity.}
  \label{fig:low-training-noise}
\end{figure}

\clearpage

\section{Architecture ablation}\label{app:architecture-ablation}

\begin{figure}[H]
  \centering
  \includegraphics[width=\linewidth,height=0.82\textheight,keepaspectratio]{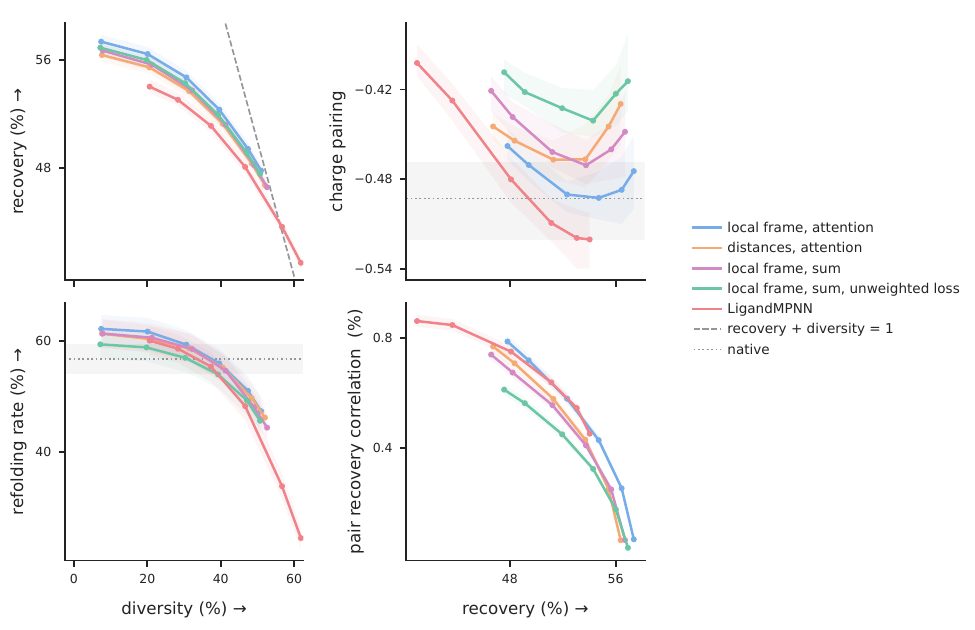}
  \caption{Recovery and refolding rate against diversity (left column), and charge pairing and pair-recovery correlation within 8~Å against recovery (right column), for four InverseFlow checkpoints, with LigandMPNN as a reference. Shaded bands show pointwise 95\% bootstrap intervals over complexes. The main checkpoint achieves higher recovery at comparable diversity, more native-like charge pairing, and stronger short-range recovery correlations than the other checkpoints. Removing Fano weighting has the strongest negative effect on charge pairing and short-range recovery correlations.}
  \label{fig:ablation}
\end{figure}

The main InverseFlow checkpoint combines local-frame backbone features, attention aggregation, and a Fano-weighted loss. To assess these choices, we compare it with checkpoints that use pairwise atom distances, sum aggregation, or sum aggregation with an unweighted loss. The main checkpoint has the highest recovery at comparable diversity, the most native-like charge pairing, and the strongest recovery correlations for nearby pairs at comparable recovery among the four InverseFlow checkpoints (Figure~\ref{fig:ablation}). The horizontal lines in the charge-pairing and refolding panels give the native references.

\subsection{Recovery by native amino acid}\label{app:residue-recovery}

We compare both InverseFlow checkpoints at start temperature $T = 0.9$ with LigandMPNN at sampling temperature $T = 0.7$ on the 354 FoldBench complexes with verified absence of training chain-cluster overlap (Section~\ref{sec:data-processing}). Among the evaluated pairs, these temperatures minimize the mean absolute diversity gap from LigandMPNN across complexes. Aggregate diversity is 47.92\% for local frames, 49.08\% for distances, and 47.46\% for LigandMPNN. For each native amino acid, we average recovery over positions of that type.

\begin{figure}[H]
  \centering
  \includegraphics[width=\linewidth,height=0.82\textheight,keepaspectratio]{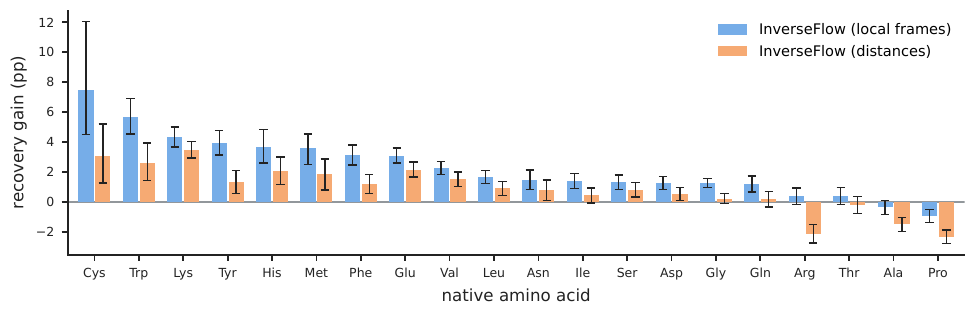}
  \caption{Recovery gains by native amino acid for InverseFlow ($T = 0.9$) relative to LigandMPNN ($T = 0.7$). Error bars show pointwise 95\% paired bootstrap intervals over complexes.}
  \label{fig:residue-recovery}
\end{figure}

\begin{figure}[H]
  \centering
  \includegraphics[width=\linewidth,height=0.82\textheight,keepaspectratio]{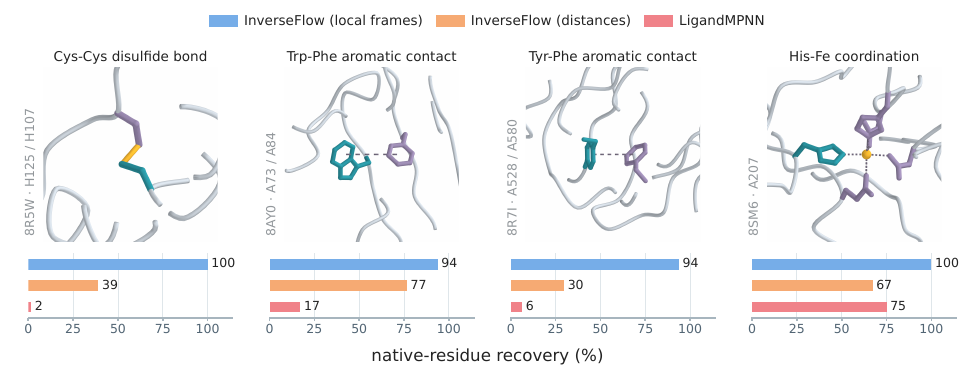}
  \caption{Native side-chain contacts at four positions where the local-frame checkpoint recovers the native amino acid more often. From left to right, the panels show a disulfide bond, two aromatic contacts, and iron coordination by histidine. Dashed lines connect aromatic ring centers or indicate metal coordination. Bars show recovery of the highlighted residue at the temperatures in Figure~\ref{fig:residue-recovery}.}
  \label{fig:residue-contacts}
\end{figure}

Local frames improve recovery over distances most for cysteine, followed by tryptophan and tyrosine (Figure~\ref{fig:residue-recovery}). Phenylalanine and histidine also benefit. The relative directions of neighboring residues may help identify where two cysteines can form a disulfide bond~\citep{petersen1999cysteines} or where a rigid aromatic ring fits among its neighbors~\citep{burley1985aromatic}. Figure~\ref{fig:residue-contacts} illustrates these contacts along with iron coordination by histidine. The gains are smaller for lysine and glutamate, whose flexible side chains can position their terminal charges in several conformations, and for valine, whose compact side chain packs close to the backbone~\citep{shapovalov2011rotamer}.

\clearpage

\section{FoldBench monomers}\label{app:monomers}

To see whether our results on interfaces extend to single chains, we repeat the comparison on the 334 FoldBench monomers. For the methods evaluated on both benchmarks, we use the same checkpoints, sampling configurations, and refolding protocol (Section~\ref{sec:experiments} and Section~\ref{sec:refolding}).

At matched diversity, InverseFlow recovers more native residues than ProteinMPNN, LigandMPNN, and ADFLIP, and is close to LASErMPNN (Figure~\ref{fig:monomers}). ESM-IF1 leads in recovery, but more InverseFlow designs refold to the target backbone. InverseFlow also improves on ADFLIP in refolding rate. ProteinMPNN and LigandMPNN refold about as often as InverseFlow at lower diversity and fall behind as diversity increases.

Two observations from the interface benchmark carry over to monomers. At $T = 1$, the charge pairing of InverseFlow designs remains close to that of native sequences (Figure~\ref{fig:monomers-physicality}). Native residues at nearby positions also tend to be recovered together (Figure~\ref{fig:monomers-pairs}). This correlation weakens with distance for most methods. For ADFLIP, it is already weak at short distances.

We also evaluate the released InverseFoldDir checkpoint by varying the concentration of its initial Dirichlet distribution. The released training configuration specifies a base backbone noise scale of 0.25~Å, modulated by diffusion time and structural uncertainty. It has the lowest native recovery of the models we compare, and changing the concentration barely affects recovery across the limited diversity range it reaches. Its refolding rate is also lower than InverseFlow's at matched diversity (Figure~\ref{fig:monomers}). InverseFlow, ProteinMPNN, LigandMPNN, ESM-IF1, and LASErMPNN each have a configuration with a higher refolding rate at greater diversity than every InverseFoldDir configuration. It takes over thirty times as many GPU-hours per configuration as InverseFlow under the timing protocol in Table~\ref{tab:runtime}. The CATH v4.2 benchmark in the InverseFoldDir preprint~\citep{tartici2026inverse} reports structural self-consistency alone, without matching diversity.

\par\vfill
\begin{anchoredfigure}
  \centering
  \includegraphics[width=\linewidth,height=0.82\textheight,keepaspectratio]{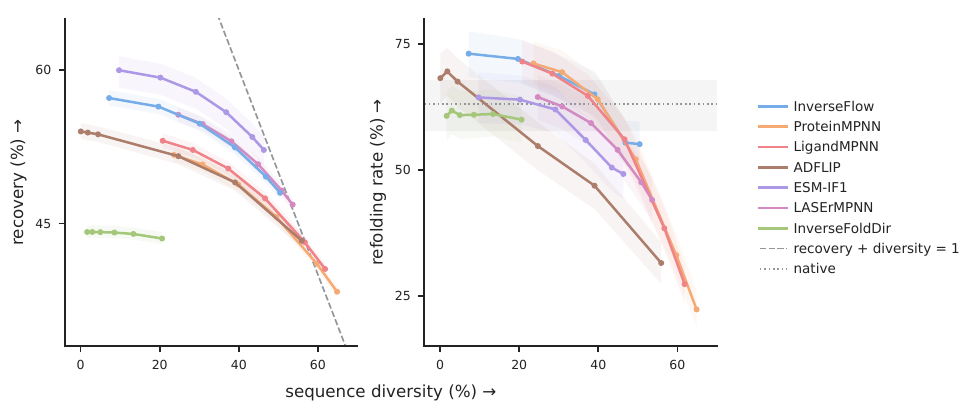}
  \caption{Native sequence recovery and refolding rate against sequence diversity on 334 FoldBench monomers. Shaded bands show pointwise 95\% bootstrap intervals over targets. The dashed line marks equal native-design and design-design agreement, and the horizontal line marks the native refolding rate. ESM-IF1 has the highest recovery across the diversity range it covers, while InverseFlow refolds more designs than ESM-IF1 at matched diversity.}
  \label{fig:monomers}
\end{anchoredfigure}

\clearpage
\vspace*{\fill}
\begin{anchoredfigure}
  \centering
  \includegraphics[width=\linewidth,height=0.82\textheight,keepaspectratio]{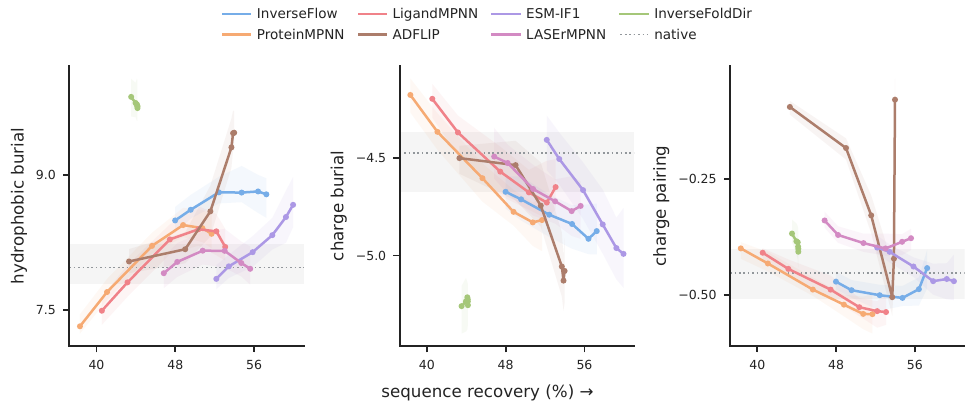}
  \caption{Hydrophobic burial, charge burial, and charge pairing against sequence recovery on FoldBench monomers. Horizontal lines mark the corresponding native values. Shaded bands show pointwise 95\% bootstrap intervals over targets. InverseFlow's charge pairing is close to the native value at $T = 1$.}
  \label{fig:monomers-physicality}
\end{anchoredfigure}

\par\vfill
\begin{anchoredfigure}
  \centering
  \includegraphics[width=\linewidth,height=0.82\textheight,keepaspectratio]{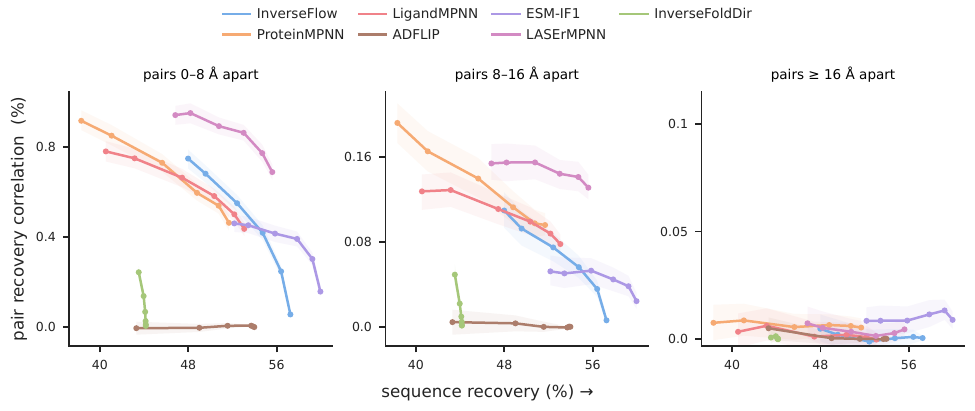}
  \caption{Pair recovery correlation as a function of sequence recovery, grouped by the distance between the two $\mathrm{C}_{\alpha}$ atoms. Shaded bands show pointwise 95\% bootstrap intervals over targets. Correlations are strongest at short distances for most methods.}
  \label{fig:monomers-pairs}
\end{anchoredfigure}

\vspace*{\fill}
\clearpage

\section{Interfaces gallery}\label{app:interfaces-gallery}

\begin{figure}[H]
  \centering
  \includegraphics[width=\linewidth,height=0.82\textheight,keepaspectratio]{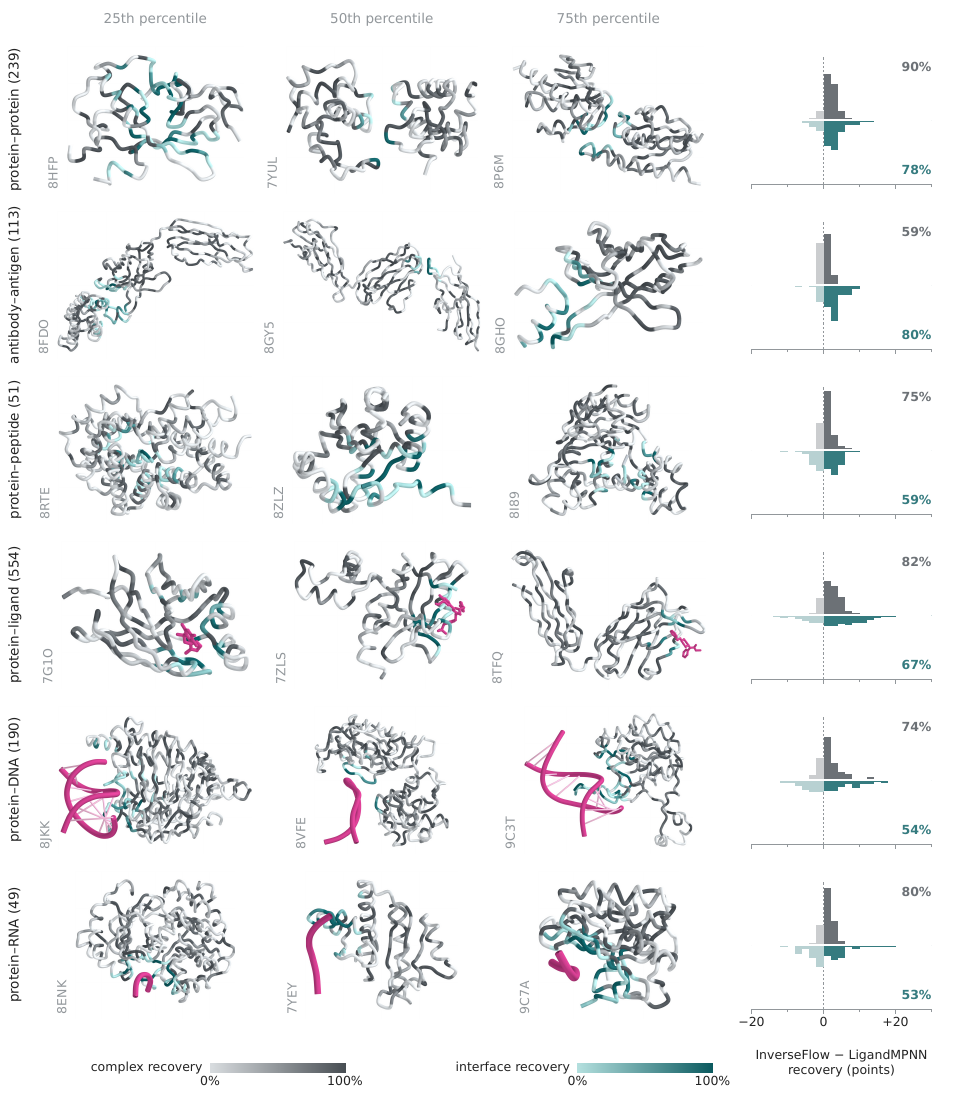}
  \caption{Example complexes for each FoldBench interface split. From left to right, the columns show complexes near the 25th, 50th, and 75th percentiles of InverseFlow's whole-complex recovery within each split at temperature $T = 0.9$. Interface residues, in teal, have a heavy atom within 5~Å of a heavy atom on the binder. The histograms show the recovery gap between InverseFlow ($T = 0.9$) and LigandMPNN ($T = 0.7$) at approximately 47\% diversity, over the whole complex above and the interface below. InverseFlow has between 59\% and 90\% fraction of complexes with higher recovery than LigandMPNN in each split.}
  \label{fig:splits-gallery}
\end{figure}

\end{document}